\documentclass{article}
\usepackage[T1]{fontenc}
\usepackage{iclr2027_conference,times}
\usepackage{amsmath,amsfonts}
\usepackage{graphicx}
\usepackage{booktabs}
\usepackage{makecell}
\usepackage{wrapfig}
\usepackage{url}
\usepackage{hyperref}

\ifdefined\XeTeXversion
  \AtBeginDocument{}
\else
  \ifdefined\pdfminorversion\pdfminorversion=7\fi
\fi

\hypersetup{
  hidelinks,
  pdftitle={M3MoE: Multi-Level Routing Capacity Allocation for Extremely Sparse Multimodal MoE Inference},
  pdfauthor={Baihui Liu, Yanqi Shi, Kaiyuan Tian, Linbo Qiao, Zhaoning Zhang}
}

\title{M$^3$MoE: \underline{M}ulti-Level Routing Capacity Allocation for Extremely Sparse \underline{M}ulti\underline{m}odal \underline{MoE} Inference}

\author{Baihui Liu, Yanqi Shi, Kaiyuan Tian, Linbo Qiao, Zhaoning Zhang \\
National Key Laboratory of Parallel and Distributed Computing, \\
College of Computer Science and Technology, \\
National University of Defense Technology \\
\texttt{\{lbh,yqshi,kyt,qiao.linbo,zhangzhaoning\}@nudt.edu.cn}
}

\begin{document}

\maketitle

\begin{abstract}
Mixture-of-Experts (MoE) has become a prevalent architecture for scaling multimodal large language models (MLLMs), yet activating multiple experts for hundreds of visual tokens can still incur substantial inference overhead. In this work, we investigate routing redundancy in MoE-based MLLMs and identify two complementary forms of heterogeneity: (\textit{i}) different MoE layers exhibit markedly different sensitivities to routing-capacity reduction, and (\textit{ii}) visual tokens within the same layer exhibit substantially different routing-weight distributions. Motivated by these observations, we propose M$^3$MoE, a multimodal-specific multi-level routing-capacity allocation framework for efficient MoE inference under a fixed visual-token expert budget. M$^3$MoE first profiles layer sensitivity through output-distribution perturbation and allocates routing capacity across MoE layers accordingly. It then redistributes each layer's budget among visual tokens by prioritizing token-expert pairs with larger routing weights, thereby preserving more routing mass under the same budget. Experiments on two representative MoE-based MLLMs across eight vision-language benchmarks show that M$^3$MoE achieves the highest normalized average performance compared with existing routing strategies across multiple capacity budgets. Under aggressive sparsity, it improves normalized average performance by up to 5.57\% over the strongest baseline while skipping more than 91\% of visual-token expert activations, and achieves up to $1.41\times$ prefill speedup under a shared optimized backend on Kimi-VL-A3B-Instruct.
\end{abstract}

\section{Introduction}

Multimodal Large Language Models (MLLMs) have recently achieved remarkable success across a wide range of vision-language tasks by integrating powerful large language models with visual encoders~\citep{lu2024deepseekvlrealworldvisionlanguageunderstanding,lin2025mindeyeslanguagereasoning,wang2025internvl35advancingopensourcemultimodal,vteam2026glm45vglm41vthinkingversatilemultimodal}. To further scale model capacity while maintaining practical inference efficiency, recent MLLMs increasingly adopt Mixture-of-Experts (MoE) architectures, where only a small subset of experts is activated for each token. Representative models such as Kimi-VL~\citep{kimiteam2025kimivltechnicalreport} and Qwen3-VL~\citep{bai2025qwen3vltechnicalreport} demonstrate that sparse expert routing provides an effective way to increase model capacity without proportionally increasing the computational cost.

Despite sparse activation, MoE-based MLLMs still incur substantial inference overhead~\citep{Huang_2026_CVPR_modes,fastmmoe}. Compared with text-only LLMs, MLLMs typically process hundreds of visual tokens for each image, making expert computation in MoE layers a dominant bottleneck during inference. Existing work has explored multiple directions for efficient MoE inference, including expert skipping~\citep{lu-etal-2024-experts,mcmoe,liu-etal-2026-alloc}, pruning~\citep{lee-etal-2025-stun,xu2026camera,chen-etal-2025-eac}, quantization~\citep{duanmu2025mxmoemixedprecisionquantizationmoe,pmlr-v267-chen25aa,MLSYS2025_9032e5c9}, and system-level optimization~\citep{kamahori2025fiddler,layerscope}. More recently, routing-capacity reduction has also been studied for multimodal MoE models. For example, FastMMoE~\citep{fastmmoe} reduces expert computation through layer-wise routing adjustment, while MoDES~\citep{Huang_2026_CVPR_modes} dynamically skips low-weight experts based on layer importance and routing weights. Methods developed for text-only MoE LLMs, such as Alloc-MoE~\citep{liu-etal-2026-alloc}, further demonstrate that routing capacity can be allocated adaptively across both layers and tokens. However, how routing capacity should be allocated for visual tokens in multimodal MoE models remains insufficiently understood, particularly under aggressive capacity reduction.

In this work, we revisit this problem from the perspective of multimodal routing heterogeneity. Through systematic profiling, we observe that routing redundancy in MoE-based MLLMs exhibits two complementary structures. First, different MoE layers exhibit significantly different sensitivities to routing capacity reduction. As shown in Fig.~\ref{fig:Qwen3_heterogeneity} \textit{Left}, reducing the routing capacity of some layers leads to a substantial shift in the output distribution, whereas others tolerate much more aggressive reduction. Second, visual tokens within the same layer exhibit highly diverse routing-weight distributions. As demonstrated in Fig.~\ref{fig:Qwen3_heterogeneity} \textit{Right}, some tokens concentrate most of their routing mass on only a few experts, while others distribute it more broadly and therefore require more expert activations to preserve the same amount of routing mass. These observations suggest that allocating an identical routing capacity across layers or visual tokens can be inefficient, especially when the available expert budget becomes highly constrained.

Motivated by these observations, we propose \textbf{M$^3$MoE}, a multi-level routing capacity allocation framework for MoE-based MLLMs. M$^3$MoE operates at two complementary levels under a fixed visual-token expert budget. At the layer level, \textit{Layer-level Sensitivity Profiling (LSP)} measures the effect of isolated routing-capacity reductions on the model's predictive distribution. The resulting sensitivity profiles guide \textit{Sensitivity-Guided Layer-wise Allocation (SLA)}, which assigns more routing capacity to layers that are less tolerant to expert reduction. At the token level, \textit{Token-wise Adaptive Routing (TAR)} redistributes each layer's allocated capacity among visual tokens according to their routing weights. By exploiting routing heterogeneity at both layer and token levels, M$^3$MoE enables more effective allocation of routing capacity under aggressive capacity reduction. Our contributions are summarized as follows:
\begin{itemize}
    \item We characterize layer-wise sensitivity and token-wise routing-mass heterogeneity in MoE-based MLLMs to guide visual-token capacity allocation.

    \item We propose \textbf{M$^3$MoE}, a routing-capacity allocation framework for MoE-based MLLMs that uses perturbation-based layer sensitivity to allocate a fixed visual-token expert budget across layers, then redistributes each layer's budget through global token--expert ranking based on routing weights.

    \item Extensive experiments on representative MoE-based MLLMs demonstrate that M$^3$MoE consistently outperforms existing routing strategies across different sparsity levels, with increasingly larger advantages under more aggressive routing capacity reduction.

\end{itemize}

\section{Related Work}

\subsection{MoE-based MLLMs}

Recent advances in multimodal large language models (MLLMs) have significantly improved performance across a wide range of vision-language tasks. Representative dense models, such as DeepSeek-VL~\citep{lu2024deepseekvlrealworldvisionlanguageunderstanding} and Qwen2.5-VL~\citep{bai2025qwen25vltechnicalreport}, achieve strong multimodal capabilities through large-scale multimodal pre-training and instruction tuning. However, continuously scaling dense architectures leads to rapidly increasing computational and memory cost during inference.
To improve model scalability, recent MLLMs have increasingly adopted the Mixture-of-Experts (MoE) architecture. Representative models, including Kimi-VL~\citep{kimiteam2025kimivltechnicalreport} and Qwen3-VL~\citep{bai2025qwen3vltechnicalreport}, replace dense feed-forward networks with sparsely activated expert modules, allowing model capacity to grow without proportionally increasing per-token computation.

Despite sparse expert activation, MoE-based MLLMs can still incur considerable inference overhead due to hundreds of visual tokens. This characteristic makes routing efficiency particularly important for MoE-based MLLMs and motivates methods that reduce unnecessary expert activation while preserving multimodal capability.
Although approaches such as Skip-Vision \citep{skipvision}, which skips visual FFN computation, and FastV \citep{fastv}, SparseVLM \citep{sparsevlm}, and VisionZip \citep{visionzip}, which prune or compress tokens, have proven effective, they are primarily designed for dense models.

\subsection{Efficient MoE Inference}

Efficient MoE inference has been studied from multiple perspectives. For routing-level acceleration, NAEE~\citep{lu-etal-2024-experts} and AdapMoE~\citep{Zhong2024AdapMoEAS} dynamically skip low-weight experts during inference. Camera~\citep{xu2026camera} and EAC-MoE~\citep{chen-etal-2025-eac} exploit structural redundancy through expert pruning and quantization. LExI~\citep{lexi} and Top-P routing~\citep{topp} already study layer- and token-adaptive expert counts. Our closest methodological predecessor, Alloc-MoE~\citep{liu-etal-2026-alloc}, allocates expert-activation budgets across both layers and tokens for text-only MoE LLMs, demonstrating that routing capacity can benefit from adaptive allocation at multiple granularities.
More recently, several methods have targeted the routing overhead of MoE-based MLLMs. FastMMoE~\citep{fastmmoe} reduces visual-token expert computation using a depth-dependent layer-wise routing strategy. MoDES~\citep{Huang_2026_CVPR_modes} combines global layer-wise importance with token-level expert importance to dynamically skip less important expert activations. These studies establish that both layer-wise and token-wise routing redundancy can be exploited for efficient multimodal MoE inference.

Building on multi-level expert-budget allocation, M$^3$MoE focuses on routing-capacity allocation for visual tokens under a fixed global expert budget. It estimates layer sensitivity through routing-capacity perturbation, allocates the global budget across layers accordingly, and further redistributes each layer's budget through global token--expert ranking. This formulation enables fine-grained routing-capacity allocation under aggressive sparsity.

\section{Motivation}

\begin{figure}[ht]
  \begin{center}
  \includegraphics[width=0.53\linewidth]{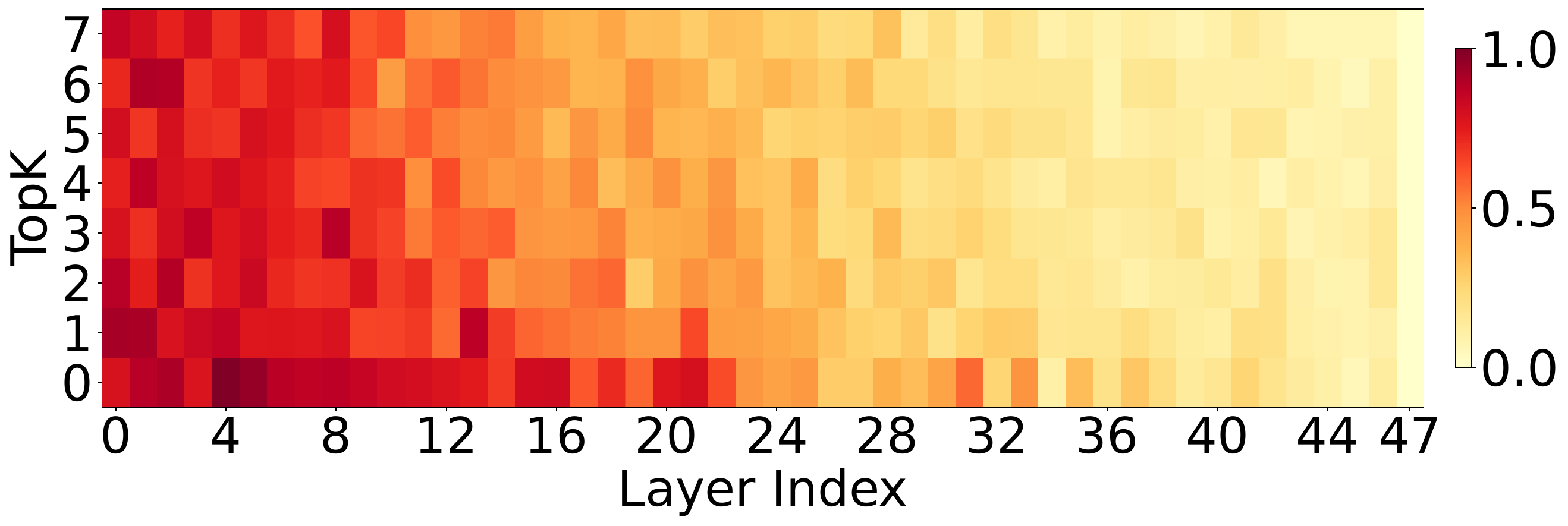}%
  \hfill
  \includegraphics[width=0.45\linewidth]{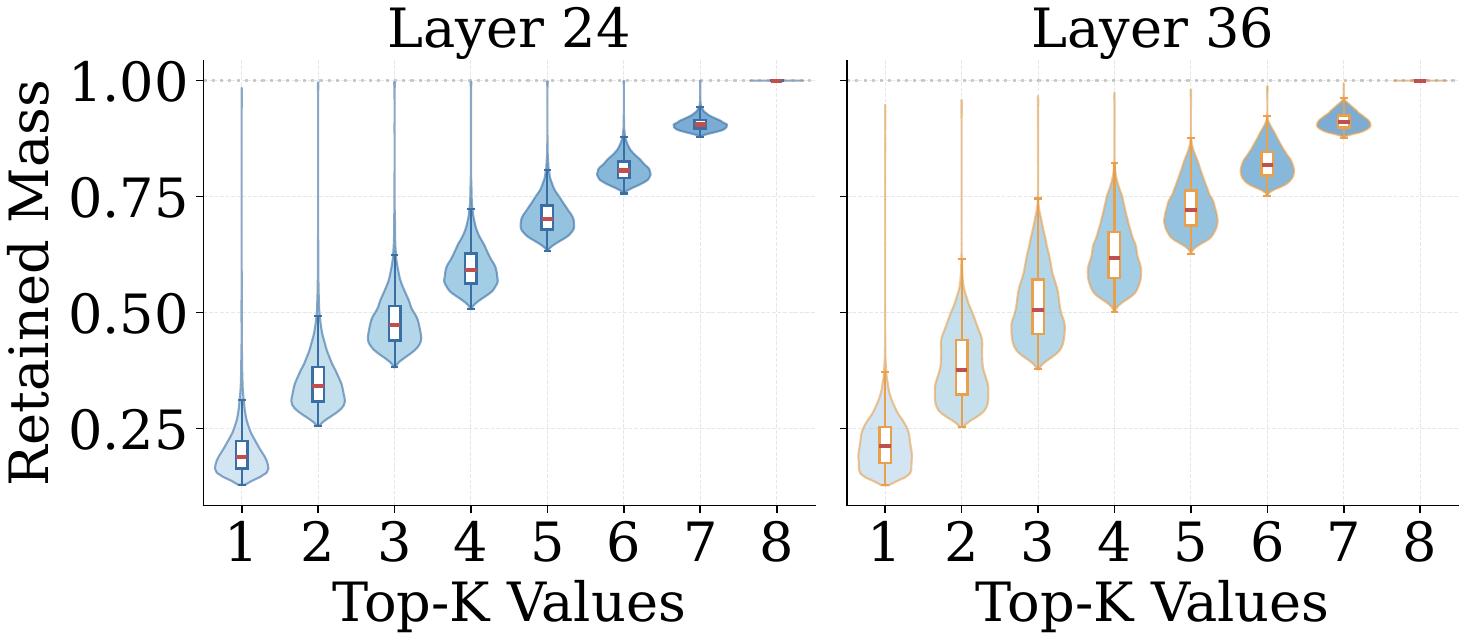}
  \end{center}
  \caption{\textit{Left}: Routing capacity reduction sensitivity of Qwen3-VL-30B-A3B-Instruct. Larger values indicate greater sensitivity. As detailed in Eq.~\eqref{eq:js_distance}. \textit{Right}: Distribution of retained routing mass across visual tokens within two representative layers of Qwen3-VL-30B-A3B-Instruct. As defined in Eq.~\eqref{eq:routing_mass}.}
  \label{fig:Qwen3_heterogeneity}
\end{figure}

\subsection{Layer-level Heterogeneity in MoE-based MLLMs}
\label{subsec:layer_level_insight}

As shown in Fig.~\ref{fig:Qwen3_heterogeneity} \textit{Left}, shallower layers exhibit substantially larger output distribution shifts (measured by JS divergence) under the same routing capacity, whereas deeper layers remain considerably more robust, indicating greater tolerance to the profiled routing-capacity reduction.
Furthermore, the degradation trends differ markedly across layers as the routing capacity decreases, suggesting that the appropriate routing capacity is inherently layer-dependent rather than uniform. A similar layer-dependent sensitivity pattern is also observed on Kimi-VL-A3B-Instruct, as shown in Appendix~\ref{app:kimi_layer_heterogeneity}, indicating that this phenomenon is not specific to Qwen3-VL-30B-A3B-Instruct.

\textit{\underline{Motivation (i)}}: The observation reveals substantial layer-wise heterogeneity in MoE-based MLLMs, motivating a layer-aware routing capacity allocation strategy that allocates the routing capacities according to layer sensitivity.

\subsection{Token-level Heterogeneity in MoE-based MLLMs}
\label{subsec:token_level_insight}

\begin{figure}[htbp]
    \begin{center}
    \includegraphics[width=\linewidth]{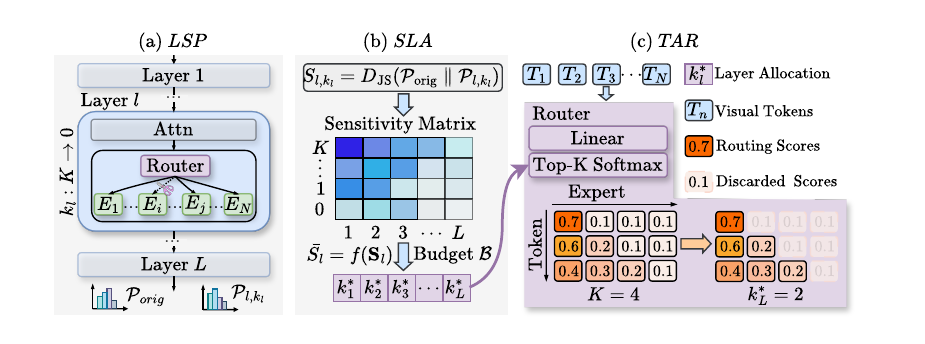}
    \end{center}
    \caption{Overview of M$^3$MoE. (a) \textit{Layer-level Sensitivity Profiling (LSP)}: Profile layer sensitivity by progressively reducing the target layer's routing capacity and measuring the JS divergence to the original output distributions. (b) \textit{Sensitivity-Guided Layer-wise Allocation (SLA)}: Allocate layer-wise routing capacities according to the profiled sensitivities under a fixed global capacity budget. (c) \textit{Token-wise Adaptive Routing (TAR)}: Redistribute each layer's routing capacity among visual tokens through global token-expert ranking.}
    \label{fig:overview}
\end{figure}

Fig.~\ref{fig:Qwen3_heterogeneity} \textit{Right} reveals substantial token-level heterogeneity in routing mass distributions. Although increasing Top-$K$ value consistently improves the retained routing mass, the improvement quickly saturates, indicating diminishing returns from activating additional experts. More importantly, under the same Top-$K$ value, the retained routing mass varies substantially across visual tokens. For example, with Top-1 routing, some visual tokens already retain more than 95\% of the routing mass, whereas others retain less than 20\%, suggesting highly diverse routing capacity requirements. We observe similar within-layer heterogeneity across additional layers; the corresponding results are provided in Appendix~\ref{app:token_heterogeneity}.

\textit{\underline{Motivation (ii)}}: The observation suggests that different visual tokens require different routing capacities to preserve sufficient routing mass, motivating a token-aware adaptive routing strategy within each layer.

\section{Methodology}

Based on the systematic analysis above, we propose M$^3$MoE, a multi-level routing capacity allocation framework for MoE-based MLLMs. As illustrated in Fig.~\ref{fig:overview}, M$^3$MoE consists of three components: \textit{Layer-level Sensitivity Profiling (LSP)} (Sec.~\ref{subsec:LSP}), which profiles the sensitivity of each MoE layer to routing capacity reduction; \textit{Sensitivity-Guided Layer-wise Allocation (SLA)} (Sec.~\ref{subsec:SLA}), which allocates routing capacity across layers under a fixed capacity budget; and \textit{Token-wise Adaptive Routing (TAR)} (Sec.~\ref{subsec:TAR}), which redistributes each layer's routing capacity among visual tokens based on their routing weights.

\subsection{Preliminaries}

\paragraph{Mixture-of-Experts Routing.}

An MoE layer replaces the standard feed-forward network with a router and $N$ experts $\mathcal{E}=\{E_1,E_2,\ldots,E_N\}$. Given an input token representation $x$, the router predicts routing weights over all experts:
\begin{equation}
w_i(x)=\frac{\exp(W_i x)}{\sum_{j=1}^{N}\exp(W_j x)},
\end{equation}
where $W_i$ denotes the routing parameter associated with the $i$-th expert.
The router then activates the Top-$K$ experts with the largest routing weights, followed by weight renormalization over the selected experts. The output is computed as:
\begin{equation}
y=\sum_{i\in\mathcal{S}(x)}
\hat{w}_i(x)E_i(x),
\end{equation}
where $E_i(\cdot)$ denotes the $i$-th expert, $\mathcal{S}(x)$ denotes the set of selected Top-$K$ experts and $\hat{w}_i(x)$ is the renormalized weight for expert $i$ within this set.

\subsection{Layer-level Sensitivity Profiling}
\label{subsec:LSP}

Based on \textit{\underline{Motivation (i)}} in Sec.~\ref{subsec:layer_level_insight}, we propose \textit{Layer-level Sensitivity Profiling (LSP)} to quantify the sensitivity of each MoE layer to routing capacity reduction.

Consider an MoE-based MLLM with $L$ MoE layers, where each layer activates $K_{\max}$ experts per token under the default routing strategy. We first perform a standard forward pass on the calibration set and denote the resulting predictive probability distribution of the first generated token as $\mathcal{P}_{\mathrm{orig}}$.
To profile the sensitivity of layer $l \in \{1,\ldots,L\}$, we apply an isolated perturbation by reducing its visual-token Top-$K$ from $K_{\max}$ to $k_l$ ($k_l \in \{0,1,\ldots,K_{\max}-1\}$), while keeping all other MoE layers unchanged. The resulting predictive distribution is denoted by $\mathcal{P}_{l,k_l}$.

The sensitivity of layer $l$ under Top-$K$ setting $k_l$ is quantified by the Jensen--Shannon (JS) divergence between the original and perturbed distributions:
\begin{equation}
S_{l,k_l}=D_{\mathrm{JS}}\!\left(\mathcal{P}_{\mathrm{orig}}\parallel\mathcal{P}_{l,k_l}\right),
\label{eq:js_distance}
\end{equation}
where larger values indicate a greater predictive-distribution change under the isolated perturbation and therefore require greater routing capacity, whereas smaller values imply higher tolerate to more aggressive routing capacity reduction.
Since JS divergence is symmetric and bounded, it provides a stable and directly comparable metric to measure the sensitivity of predictive distributions under different Top-K settings.
Finally, we average the sensitivity scores over the calibration set to obtain the layer-wise sensitivity matrix $\mathbf{S}\in\mathbb{R}^{L\times K_{\max}}$. This distributional-fidelity signal does not require reference answers to compute.

\subsection{Sensitivity-Guided Layer-wise Allocation}
\label{subsec:SLA}

As shown in Fig.~\ref{fig:Qwen3_heterogeneity} \textit{Left}, different MoE layers tolerate routing-capacity reduction to substantially different degrees. Rather than assigning the same routing capacity to every layer or relying on a predefined depth-based schedule, we propose \textit{Sensitivity-Guided Layer-wise Allocation (SLA)}. The intuition is that layers whose output distributions are more strongly affected by routing-capacity reduction should preserve more expert activations, whereas less sensitive layers can tolerate more aggressive reduction.

Formally, let $\mathcal{B}$ denote the total visual-token routing capacity budget across all $L$ MoE layers. Here $\mathcal{B}=L\bar{K}$ counts per-layer capacities; a sequence with $N_v$ visual tokens has $N_v\mathcal{B}$ routed activations. For each layer $l$, \textit{LSP} provides a sensitivity profile $\mathbf{S}_l=\{\mathbf{S}_{l,k_l}\}_{k_l=0}^{K_{\max}-1}$, which characterizes the output-distribution perturbation induced by different routing capacities.
To obtain a layer-level sensitivity signal that summarizes its behavior across different reduction levels, we aggregate the profile as
\begin{equation}
\bar{S}_l =
\frac{1}{K_{\max}}
\sum_{k=0}^{K_{\max}-1} S_{l,k}.
\end{equation}
A larger $\bar{S}_l$ indicates that the model output is more sensitive to reducing the routing capacity of layer $l$, suggesting that this layer should retain a larger share of the available expert budget.

We convert the relative layer sensitivities into a bounded continuous allocation by proportionally distributing the global budget, capping any layer at $K_{\max}$, and redistributing the residual budget among unsaturated layers until
\begin{equation}
\sum_{l=1}^{L}\tilde{k}_l=\mathcal{B}, \qquad 0\leq \tilde{k}_l\leq K_{\max}.
\end{equation}
We then set $k_l^*=\lfloor\tilde{k}_l\rfloor$ and assign the remaining capacity to layers with the largest fractional parts until $\sum_{l=1}^{L}k_l^*=\mathcal{B}$.

Notably, the fine-grained sensitivity values $S_{l,k}$ are obtained through isolated single-layer perturbations, where all other layers remain at their default routing capacities. Directly optimizing the sum of these values across layers therefore implicitly treats independently profiled sensitivities as an additive objective under simultaneous multi-layer reduction. SLA instead uses the complete sensitivity profile to derive a compact layer-level allocation signal without making this additivity assumption. We empirically compare SLA with an exact dynamic-programming allocator that directly optimizes the full layer-capacity sensitivity matrix in Appendix~\ref{app:dp_details}.

\subsection{Token-wise Adaptive Routing}
\label{subsec:TAR}

While \textit{SLA} determines how the global visual-token expert budget is distributed across MoE layers, it does not specify how each layer's budget should be assigned among individual visual tokens. Based on \underline{Motivation (\textit{ii})}, we propose \textit{Token-wise Adaptive Routing (TAR)}, which redistributes each layer's expert budget among visual tokens according to their routing weights.

Consider the $l$-th MoE layer with routing capacity $k_l^*$. Let $N_v$ denote the number of visual tokens in a sequence. We preserve the default capacity $K_{\max}$ for text tokens and apply routing-capacity reduction only to visual tokens. This design choice is empirically validated in Sec.~\ref{subsec:ablation_study}. For visual tokens, the total routing capacity is: $\mathcal{B}_{l}=N_v\times k_l^*$.
Let $\hat{w}_{t,j}$ denote the normalized routing weight of the $j$-th highest-ranked expert for visual token $t$, where normalization is performed over the original Top-$K_{\max}$ selected experts. After selection, retained coefficients and any model-specific routing scale are preserved without further renormalization.
For a token assigned with $k$ experts, the retained routing mass is:
\begin{equation}
R_t(k)=\sum_{j=1}^{k}\hat{w}_{t,j}, \label{eq:routing_mass}
\end{equation}
which measures the proportion of the routing mass preserved after routing capacity reduction. Let $\mathcal{A}$ denote the set of activated token--expert pairs, and let $\mathcal{A}_t=\{(t,j)\in\mathcal{A}\}$ denote the activated experts assigned to token $t$. \textit{TAR} seeks to maximize the total retained routing mass under the capacity budget constraint:
\begin{equation}
\begin{aligned}
\max_{\mathcal A}\quad &
\sum_{(t,j)\in\mathcal A}\hat{w}_{t,j} \\
\text{s.t.}\quad
&
|\mathcal A|=\mathcal B_l, \quad0\le |\mathcal A_t|\le K_{\max},
\quad \forall t\in\mathcal V,
\end{aligned}
\end{equation}
where $|\mathcal A_t|=0$ indicates that token $t$ skips all routed experts. The token remains in the sequence; only its routed-expert contribution is zero, while the residual path and any shared-expert branch retain their original operations.
Since all routing weights are non-negative, the optimal solution is obtained by globally selecting the $\mathcal{B}_l$ largest routing weights across all token--expert pairs. This maximizes aggregate retained routing mass, but does not guarantee coverage or additional experts for tokens with dispersed weights. The extra selection cost is included in our timing. Appendix~\ref{app:additional_coverage} gives a local truncation-error bound and a coverage-aware comparison.

\section{Experiments}

\subsection{Experimental Setup}

\paragraph{Models and Benchmarks.}
\begin{wraptable}{r}{0.48\linewidth}
  \vspace{-1.5em}
  \caption{Comparison of LLM backbone architectures for the two evaluation models.}
  \label{tab:model_details}
  \begin{center}
  \resizebox{\linewidth}{!}{%
  \begin{tabular}{l@{}c@{\hspace{6pt}}c@{\hspace{6pt}}c}
    \toprule
    \textbf{Model} & \makecell[c]{\textbf{\# MoE} \\ \textbf{Layers}}
                   & \makecell[c]{\textbf{\# Act. / Tot.} \\ \textbf{Params.}}
                   & \makecell[c]{\textbf{\# Act. / Tot.} \\ \textbf{Experts}} \\
    \midrule
    Kimi-VL  & 26 & 2.4B / 15.7B & 6 / 64 \\
    \addlinespace
    Qwen3-VL & 48 & 3.3B / 30.5B & 8 / 128 \\
    \bottomrule
  \end{tabular}
  }
  \end{center}
  \vspace{-0.6em}
\end{wraptable}
We evaluate M$^3$MoE on Kimi-VL-A3B-Instruct~\citep{kimiteam2025kimivltechnicalreport} and Qwen3-VL-30B-A3B-Instruct~\citep{bai2025qwen3vltechnicalreport}. For brevity, we refer to them as Kimi-VL and Qwen3-VL in the subsequent experiments. As shown in Tab.~\ref{tab:model_details}, these two models differ in architecture, scale, MoE configurations and router characteristics. We evaluate our method on eight benchmarks, which can be grouped into three categories: OCR-intensive (TextVQA$_\text{val}$~\citep{textvqa}, DocVQA$_\text{val,lite}$~\citep{docvqa}, OCRBench~\citep{ocrbench}), diagram and chart reasoning (ChartQA~\citep{chartqa}, AI2D~\citep{ai2d}), and general-purpose multimodal understanding (MMStar~\citep{mmstar}, MMBench$_\text{dev,en}$~\citep{mmbench}, MME~\citep{mme}), covering a broad spectrum from fine-grained textual perception to high-level visual reasoning.

\paragraph{Baselines.}
We compare M$^3$MoE with several representative routing-capacity reduction methods.
Specifically, \textbf{Uniform} assigns the same routing capacity to all MoE layers and visual tokens. We omit it at $\bar{K}=0.5$, since a uniform per-token routing capacity below one expert cannot be implemented with standard integer Top-$K$ routing.
\textbf{Ascend} and \textbf{Descend} serve as heuristic layer-wise allocation baselines, distributing routing capacity monotonically across layers in opposite directions.
We adapt \textbf{Alloc-MoE}~\citep{liu-etal-2026-alloc} to visual tokens in MoE-based MLLMs.
For MLLM-specific baselines, we compare with \textbf{FastMMoE}~\citep{fastmmoe} and \textbf{MoDES}~\citep{Huang_2026_CVPR_modes}.
Detailed adaptations, hyperparameter settings, and budget-matching procedures are provided in Appendix~\ref{app:baseline_details}. MoDES is approximately budget-matched: its frozen calibration threshold permits evaluation-time variation. Appendix~\ref{app:additional_budgets} reports modality-wise and overall prefill budgets, including original-scope comparisons calibrated toward a common overall routing budget.

\paragraph{Implementation Details.}
We follow the official \texttt{lmms-eval}~\citep{lmms-evel} benchmark for performance evaluation. For layer-wise sensitivity profiling, we randomly sample 128 examples from GQA~\citep{hudson2019gqa} as the calibration set. Ablation studies on the calibration set are presented in Sec.~\ref{subsec:ablation_study}. Since visual tokens are processed only during the prefill stage, we report prefill latency and speedup on Kimi-VL for inference efficiency evaluation. Details of our optimized
prefill path are in Appendix~\ref{app:prefill_impl}. All experiments are conducted on H100 80GB GPU.

\subsection{Main Results}

\begin{table}[th]
\caption{Kimi-VL performance under different Average-$K$ (average routing capacity of visual tokens across all MoE layers). Avg.(\%) is the average normalized score across all benchmarks, each normalized by default $K=6$. Best and second-best are bold and underlined, respectively. Parentheses report M$^3$MoE's improvement over the strongest baseline at the same target visual-token budget.}
\label{tab:main_results_Kimi}
\begin{center}
\resizebox{\linewidth}{!}{%
\begin{tabular}{l|c@{\hspace{5pt}}c@{\hspace{5pt}}c@{\hspace{5pt}}c@{\hspace{5pt}}c@{\hspace{12pt}}c@{\hspace{10pt}}c@{\hspace{3pt}}c|c}
\toprule
\textbf{Method} & \textbf{TextVQA} & \textbf{ChartQA} & \textbf{MMStar} & \textbf{MMBench} & \textbf{MME} & \textbf{AI2D} & \textbf{DocVQA} & \textbf{OCRBench} & \textbf{Avg.(\%) $\uparrow$} \\
\midrule
\textit{K=6 (Default)} & 88.70 & 89.44 & 49.55 & 83.33 & 2201 & 83.61 & 97.78 & 83.60 & 100.00 \\
\midrule
\multicolumn{10}{c}{\textit{$\bar{K}=2$ (Skip 66.67\% Visual Expert Activations)}} \\
\midrule
Uniform & \underline{87.85} & 88.28 & \textbf{49.30} & 82.65 & 2181 & 83.00 & \textbf{97.62} & \underline{82.70} & \underline{99.19} \\
Ascend & 80.05 & 70.48 & 46.48 & 77.41 & 1792 & 77.20 & 87.00 & 72.00 & 88.08 \\
Descend & 86.71 & \underline{88.72} & \textbf{49.30} & 82.89 & \textbf{2210} & 83.10 & 97.30 & 82.20 & \underline{99.19} \\
FastMMoE & 84.12 & 83.48 & 48.64 & 82.39 & \underline{2198} & \textbf{83.68} & 97.16 & 79.60 & 97.47 \\
Alloc-MoE & 85.10 & 85.52 & 48.27 & \textbf{83.08} & 2179 & \underline{83.48} & 97.22 & 80.40 & 97.89 \\
MoDES & 84.85 & 87.92 & 47.98 & 82.53 & 2173 & 82.68 & 97.02 & 79.40 & 97.71 \\
M$^3$MoE (Ours) & \textbf{88.18} & \textbf{89.40} & \underline{49.15} & \underline{82.90} & 2195 & 83.26 & \underline{97.32} & \textbf{84.10} & \textbf{99.69 {\footnotesize(+0.50)}} \\
\midrule
\multicolumn{10}{c}{\textit{$\bar{K}=1$ (Skip 83.33\% Visual Expert Activations)}} \\
\midrule
Uniform & \underline{83.16} & 84.68 & 47.12 & 81.69 & 2101 & 81.90 & 94.17 & 74.50 & 95.05 \\
Ascend & 73.42 & 56.88 & 45.22 & 77.32 & 1724 & 76.88 & 81.67 & 63.40 & 82.51 \\
Descend & 81.71 & 79.88 & \underline{47.44} & 80.76 & 2065 & \underline{82.42} & \underline{96.09} & \underline{74.80} & 94.28 \\
FastMMoE & 80.27 & 73.88 & 46.47 & 79.12 & 1982 & 79.95 & 93.94 & 72.90 & 91.35 \\
Alloc-MoE & 80.89 & 77.16 & 47.38 & 79.38 & 1976 & 80.63 & 93.87 & 72.60 & 92.18 \\
MoDES & 81.84 & \underline{84.80} & 47.38 & \underline{81.75} & \underline{2141} & 82.12 & 95.54 & 74.30 & \underline{95.36} \\
M$^3$MoE (Ours) & \textbf{86.94} & \textbf{88.40} & \textbf{48.67} & \textbf{82.22} & \textbf{2163} & \textbf{82.45} & \textbf{97.26} & \textbf{81.10} & \textbf{98.39 {\footnotesize(+3.03)}} \\
\midrule
\multicolumn{10}{c}{\textit{$\bar{K}=0.5$ (Skip 91.67\% Visual Expert Activations)}} \\
\midrule
Ascend & 73.36 & 56.24 & 45.27 & 77.06 & 1755 & 77.07 & 81.28 & 62.70 & 82.43 \\
Descend & \underline{80.11} & \underline{76.24} & \underline{46.20} & 79.12 & \underline{1986} & \underline{80.89} & \underline{93.81} & \underline{72.00} & \underline{91.60} \\
FastMMoE & 76.59 & 64.80 & 45.62 & 77.58 & 1794 & 78.40 & 87.51 & 66.80 & 86.08 \\
Alloc-MoE & 76.55 & 66.24 & 45.80 & 77.75 & 1810 & 78.34 & 87.74 & 67.70 & 86.59 \\
MoDES & 79.83 & 76.20 & 45.80 & \underline{79.18} & 1871& 80.34 & 91.49 & 70.40 & 90.19 \\
M$^3$MoE (Ours) & \textbf{84.23} & \textbf{86.65} & \textbf{47.95} & \textbf{82.39} & \textbf{2156} & \textbf{82.80} & \textbf{97.06} & \textbf{78.30} & \textbf{97.17 {\footnotesize(+5.57)}} \\
\bottomrule
\end{tabular}
}
\end{center}
\end{table}

\paragraph{Overall Performance.}
Tab.~\ref{tab:main_results_Kimi} compares M$^3$MoE with representative routing baselines under different global capacity budgets on Kimi-VL. Across all Average-$K$ settings, M$^3$MoE consistently achieves the highest average normalized performance, surpassing the strongest baseline by up to +5.57\% while retaining 97.17\% of the default performance under the most aggressive setting.
Compared with heuristic layer-wise strategies, M$^3$MoE achieves substantially higher performance, demonstrating the importance of sensitivity-guided capacity allocation. It also consistently outperforms Alloc-MoE, suggesting the benefit of explicitly accounting for multimodal-specific routing heterogeneity when allocating visual-token capacity.
Compared with MLLM-specific FastMMoE and MoDES, M$^3$MoE further demonstrates the effectiveness of combining sensitivity-guided layer allocation with routing-weight-based visual-token redistribution under the same target visual-token budget.

\paragraph{Performance under Aggressive Routing Capacity Reduction.}
The advantage of M$^3$MoE becomes increasingly pronounced as the capacity budget decreases. On Kimi-VL, the improvement over the strongest baseline increases from 0.50\% at $\bar{K}=2$ to 3.03\% at $\bar{K}=1$, and further to 5.57\% at $\bar{K}=0.5$, indicating that M$^3$MoE utilizes constrained routing budgets more effectively, particularly under aggressive sparsity.

\paragraph{Generalization Across Models and Tasks.}
We further evaluate M$^3$MoE on Qwen3-VL, with complete results reported in Appendix~\ref{app:qwen3_results} (Tab.~\ref{tab:main_results_Qwen3}). Despite architectural differences, M$^3$MoE shows consistent behavior across models and budgets, outperforming the strongest baseline on Qwen3-VL by 1.57\%, 2.41\%, and 3.01\% at $\bar{K}=2$, $1$, and $0.5$, respectively, while retaining 96.27\% of the default performance at $\bar{K}=0.5$.
These results demonstrate that the proposed multi-level routing capacity allocation generalizes across different MoE-based MLLMs and downstream tasks. Additional video and 122B-model evaluations are reported in Appendices~\ref{app:additional_video} and~\ref{app:additional_scale}.

\subsection{Efficiency Analysis}

\paragraph{Profiling Efficiency.}
\begin{figure}[t]
    \begin{center}

    \includegraphics[width=0.4\linewidth]{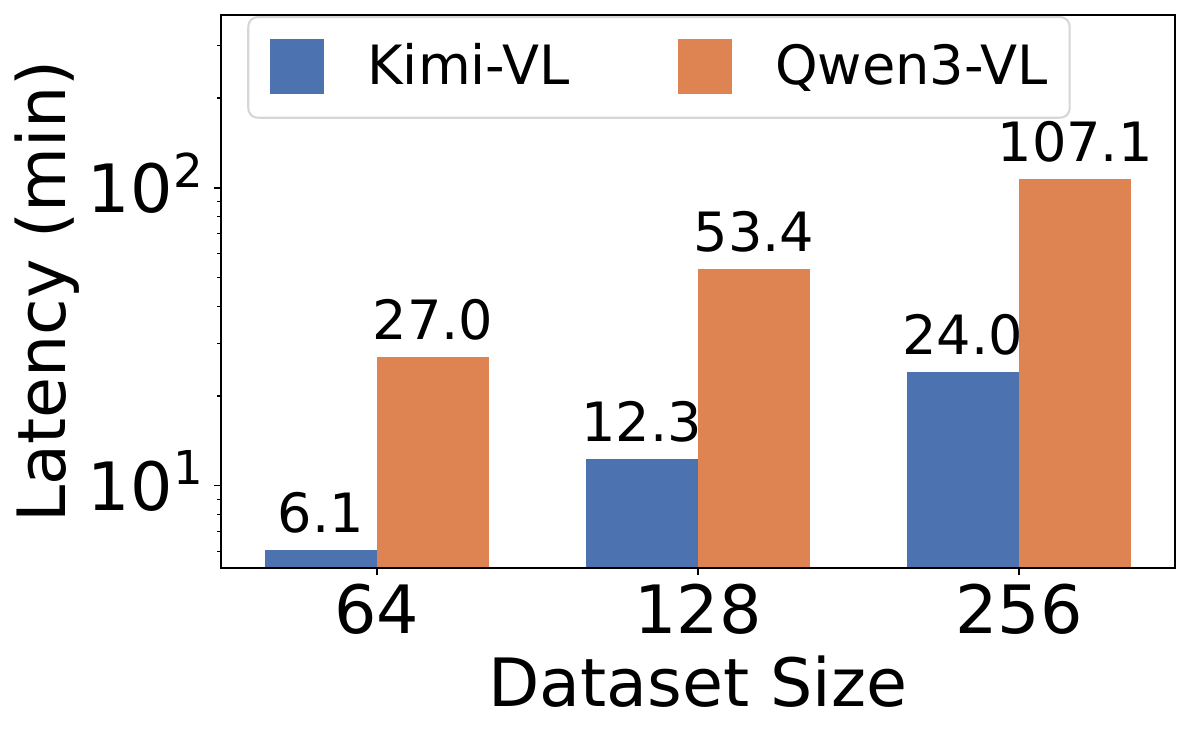}
    \includegraphics[width=0.5\linewidth]{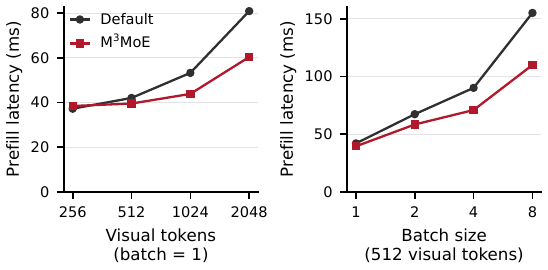}
    \end{center}
    \caption{
    \textit{(Left)}: sensitivity-analysis latency (min) on Kimi-VL and Qwen3-VL across different dataset sizes (batch size = 32). \textit{(Middle \& Right)}: shared-backend backbone-prefill latency of Kimi-VL versus visual-token count (batch size 1) and batch size (512 visual tokens), at $\bar{K}=0.5$.
    }
    \label{fig:profiling_efficiency}
\end{figure}
Fig.~\ref{fig:profiling_efficiency} \textit{(Left)} reports offline \textit{LSP} latency on Kimi-VL and Qwen3-VL across calibration set sizes. It scales roughly linearly with sample count: 64 samples take 6 min for Kimi-VL and 27 min for Qwen3-VL. Profiling runs once per model; the sensitivity matrix is reused by lightweight \textit{SLA} to generate layer-wise routing allocations for arbitrary global capacity budgets. Thus, profiling is fully amortized offline and adds no inference overhead.

\paragraph{Prefill Efficiency.}
Default and M$^3$MoE share lightweight gating and Triton grouped GEMM. Fig.~\ref{fig:profiling_efficiency} \textit{(Middle \& Right)} shows speedups of $0.97\times$, $1.06\times$, $1.21\times$, and $1.34\times$ at 256, 512, 1024, and 2048 visual tokens with batch size 1. At 512 visual tokens, speedups are $1.15\times$, $1.27\times$, and $1.41\times$ for batch sizes 2, 4, and 8. Small workloads can lose the computational saving to routing overhead. Timing covers prepared multimodal embeddings through final backbone normalization, excluding visual encoding and autoregressive decoding. Appendix~\ref{app:additional_efficiency} gives the protocol, original-path controls, video-prefill measurements, and generation-length analysis. Generated text retains default routing, so full-generation benefits decrease as decoding grows. Table~\ref{tab:additional_scale_prefill} extends shared-backend prefill measurements to Qwen3.5-122B-A10B, with $1.12$--$1.35\times$ speedups across the three visual-token budgets.

\subsection{Ablation Studies}
\label{subsec:ablation_study}

\paragraph{Effect of Each Component.}

\begin{table}[th]
\begin{minipage}[t]{0.47\linewidth}
\centering
\caption{Ablation of \textit{SLA} and \textit{TAR} on Kimi-VL. Starting from Descend, we evaluate +\textit{SLA}, +\textit{TAR}, and both (M$3$MoE).
}
\label{tab:ablation}
\resizebox{\linewidth}{!}{%
\begin{tabular}{l|c@{\hspace{6pt}}c@{\hspace{6pt}}c}
\toprule
\textbf{Method} & $\mathbf{\bar{K}=2}$ & $\mathbf{\bar{K}=1}$ & $\mathbf{\bar{K}=0.5}$ \\
\midrule
Descend & 99.19 & 94.28 & 91.60 \\
\midrule
+ \textit{SLA} & 99.35 {\footnotesize(+0.16)} & 97.57 {\footnotesize(+3.29)} & 95.76 {\footnotesize(+4.16)} \\
+ \textit{TAR} & 99.44 {\footnotesize(+0.25)} & 94.46 {\footnotesize(+0.18)} & 92.05 {\footnotesize(+0.45)} \\
M$^3$MoE & \textbf{99.69 {\footnotesize(+0.50)}} & \textbf{98.39 {\footnotesize(+4.11)}} & \textbf{97.17 {\footnotesize(+5.57)}} \\
\bottomrule
\end{tabular}
}
\end{minipage}
    \hfill
    \begin{minipage}[t]{0.49\linewidth}
    \caption{\textit{TAR} selection strategy ablation on Kimi-VL under the same \textit{SLA} allocation. Parentheses denote performance change relative to \textit{SLA}.
    }
    \label{tab:counterfactual}
    \resizebox{\linewidth}{!}{%
    \begin{tabular}{l@{\hspace{5pt}}|c@{\hspace{5pt}}c@{\hspace{5pt}}c}
    \toprule
    \textbf{Strategy} & $\mathbf{\bar{K}=2}$ & $\mathbf{\bar{K}=1}$ & $\mathbf{\bar{K}=0.5}$ \\
    \midrule
    \textit{SLA} & 99.35 & 97.57 & 95.76 \\
    \midrule
    +Random & 97.22 {\footnotesize(-2.13)} & 92.60 {\footnotesize(-4.97)} & 89.75 {\footnotesize(-6.01)} \\
    +Min & 86.17 {\footnotesize(-13.18)} & 83.75 {\footnotesize(-13.82)} & 83.07 {\footnotesize(-12.69)} \\
    +Top (Ours) & \textbf{99.69 {\footnotesize(+0.34)}} & \textbf{98.39 {\footnotesize(+0.82)}} & \textbf{97.17 {\footnotesize(+1.41)}} \\
    \bottomrule
    \end{tabular}
    }
    \centering
    \end{minipage}
\end{table}

Tab.~\ref{tab:ablation} shows that both SLA and TAR consistently improve upon the Descend baseline across all Average-$K$ settings. Under extreme sparsity ($\bar{K}=0.5$), SLA contributes the largest gain (+4.16\%), highlighting the importance of effective layer-wise capacity allocation when the routing budget is highly constrained. TAR further refines the allocation within each layer, with its benefit naturally depending on the quality of the layer-level capacities provided by SLA. Combining both components consistently achieves the best performance, yielding up to a 5.57\% improvement over Descend. These results demonstrate the complementary roles of SLA for layer-level allocation and TAR for token-level refinement. The Alloc-MoE component-swap comparison is in Appendix~\ref{app:additional_components}.

\paragraph{Visual vs. Text Routing Reduction.}

\begin{wraptable}{r}{0.4\linewidth}
\vspace{-1.0em}
\caption{
Effect of reducing routing capacity for different token types on Kimi-VL.
Details are provided in Appendix~\ref{app:token_type_ablation}.
}
\label{tab:token_type_ablation}
\begin{center}
\resizebox{\linewidth}{!}{%
\begin{tabular}{l|c}
\toprule
\textbf{Routing Reduction} & \textbf{Avg.(\%) $\uparrow$} \\
\midrule
None ($K=6$)               & 100.00 \\

\midrule

Visual only ($K_v=1$)      & \textbf{95.05} \\
Text only ($K_t=1$)        & 90.17 \\
Visual + Text ($K_v=K_t=1$)& 86.93 \\
\bottomrule
\end{tabular}
}
\end{center}
\vspace{-1.5em}
\end{wraptable}
To determine which token type is more suitable for routing reduction, we reduce visual and text routing from $K=6$ to $K=1$ separately. As shown in Tab.~\ref{tab:token_type_ablation}, visual-only reduction retains 95.05\% of the default performance, compared with 90.17\% for text-only reduction and 86.93\% when both are reduced. This indicates that text-token routing is substantially more sensitive to aggressive capacity reduction. Since multimodal inputs also contain many more visual tokens, reducing visual-token routing provides a more favorable performance--efficiency trade-off. Accordingly, M$^3$MoE applies capacity reduction only to visual tokens. Unlike token pruning, zero-expert tokens remain in attention; Appendix~\ref{app:additional_token_reduction} compares FastV and VisionZip.

\paragraph{Selection Strategy of \textit{TAR}.}

To isolate the effect of token--expert selection in \textit{TAR}, we compare the proposed Top strategy with Random selection and Min selection, which chooses the lowest-scoring pairs, while keeping the layer-wise capacities fixed. As shown in Tab.~\ref{tab:counterfactual}, Top consistently performs best, whereas Random and Min cause substantial degradation. The widening gap at lower budgets further indicates that effective token-wise selection becomes increasingly important under sparse expert activation, validating the proposed Top strategy.

\paragraph{Impact of Calibration Set and Sample Size.}
\begin{wraptable}{r}{0.42\linewidth}
\vspace{-1.5em}
\caption{
Ablation on calibration set type and size for \textit{LSP} on Kimi-VL. Average performance (\%) over $\bar{K}=2,1,0.5$, normalized by default $K=6$.
}
\label{tab:ablation_calibration}
\begin{center}
\resizebox{\linewidth}{!}{%
\begin{tabular}{l|cccc}
\toprule
\textbf{Dataset} & \textbf{32} & \textbf{64} & \textbf{128} & \textbf{256} \\
\midrule
GQA        & 97.75 & 97.70 & 97.56 & 97.56 \\
ScienceQA  & 97.83 & 97.85 & 97.64 & 97.65 \\
\bottomrule
\end{tabular}
}
\end{center}
\vspace{-0.6em}
\end{wraptable}

Tab.~\ref{tab:ablation_calibration} evaluates how the type and size of the calibration set affect \textit{LSP}. To isolate the effect of calibration, we evaluate the resulting \textit{SLA} allocations without applying \textit{TAR}. Overall, the layer-wise allocation is robust to both the calibration dataset and its size. Using either GQA~\citep{hudson2019gqa} or ScienceQA~\citep{scienceqa} yields similar performance across different sample sizes, and increasing the calibration set beyond 64 samples provides little additional benefit. These results indicate that stable layer sensitivity profiles and routing-capacity allocations can be obtained from a small calibration set.

\clearpage
\subsection{Visualization Analysis}
\label{sec:visualization}

\begin{wrapfigure}{r}{0.51\linewidth}
    \vspace{-1.5em}
    \begin{center}
    \includegraphics[width=\linewidth]{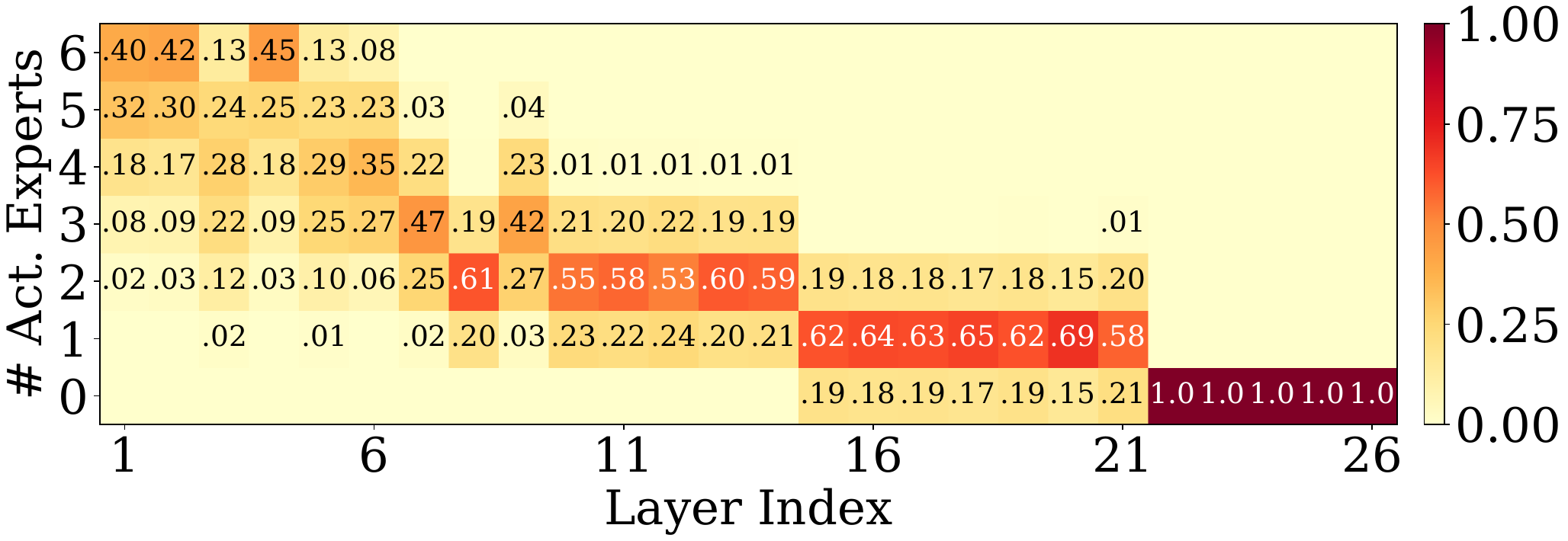}
    \end{center}
    \vspace{-0.6em}
    \caption{Distribution of visual-token routing capacities across MoE layers in Kimi-VL at $\bar{K}=2$. Each cell indicates the fraction of visual tokens assigned the corresponding number of routed experts.}
    \label{fig:routing_capacity_distribution}
    \vspace{-1.6em}
\end{wrapfigure}
\paragraph{Depth-dependent allocation.}
Fig.~\ref{fig:routing_capacity_distribution} shows that shallow layers retain more expert activations, while deep layers undergo greater reduction, with the final several layers skipping all routed experts for visual tokens. This trend agrees with the sensitivity analysis in Sec.~3.1 and the allocation pattern reported by Alloc-MoE~\citep{liu-etal-2026-alloc}, extending the observation to visual-token routing in multimodal MoE models.

\paragraph{Within-layer heterogeneity.}
Visual tokens within the same layer receive different numbers of experts through TAR under the fixed layer budget. This complements the ablation results in Sec.~\ref{subsec:ablation_study}, illustrating how SLA and TAR allocate capacity across layers and tokens, respectively.

\section{Conclusion}
In this paper, we propose M$^3$MoE, a multi-level routing capacity allocation framework for MoE-based MLLMs that exploits routing heterogeneity at both layer and token levels to optimize routing capacity allocation for visual tokens under a fixed capacity budget. Extensive experiments demonstrate that M$^3$MoE consistently outperforms existing representative routing strategies, with increasingly larger improvements under aggressive routing capacity reduction.

\section*{AI Use Statement}

Generative AI tools were used to assist with language polishing, grammatical correction, and consistency checking during the preparation of this manuscript. They were not used to generate experimental results or independently determine the scientific conclusions of this work. The authors reviewed and verified all AI-assisted content and take full responsibility for the accuracy, originality, and integrity of the manuscript.

\section*{Reproducibility Statement}
The proposed method, experimental setup, baselines, and evaluation protocol are described in the main text and appendices. We provide implementation details for sensitivity profiling, routing-capacity allocation, and efficient prefill in the appendix. All datasets and benchmarks used in this work are publicly available.

\clearpage
\bibliography{iclr2027_conference}
\bibliographystyle{iclr2027_conference}

\clearpage
\appendix

\section{Layer-level Heterogeneity on Kimi-VL-A3B-Instruct}
\label{app:kimi_layer_heterogeneity}

\begin{figure}[ht]
  \begin{center}
  \includegraphics[width=0.4\linewidth]{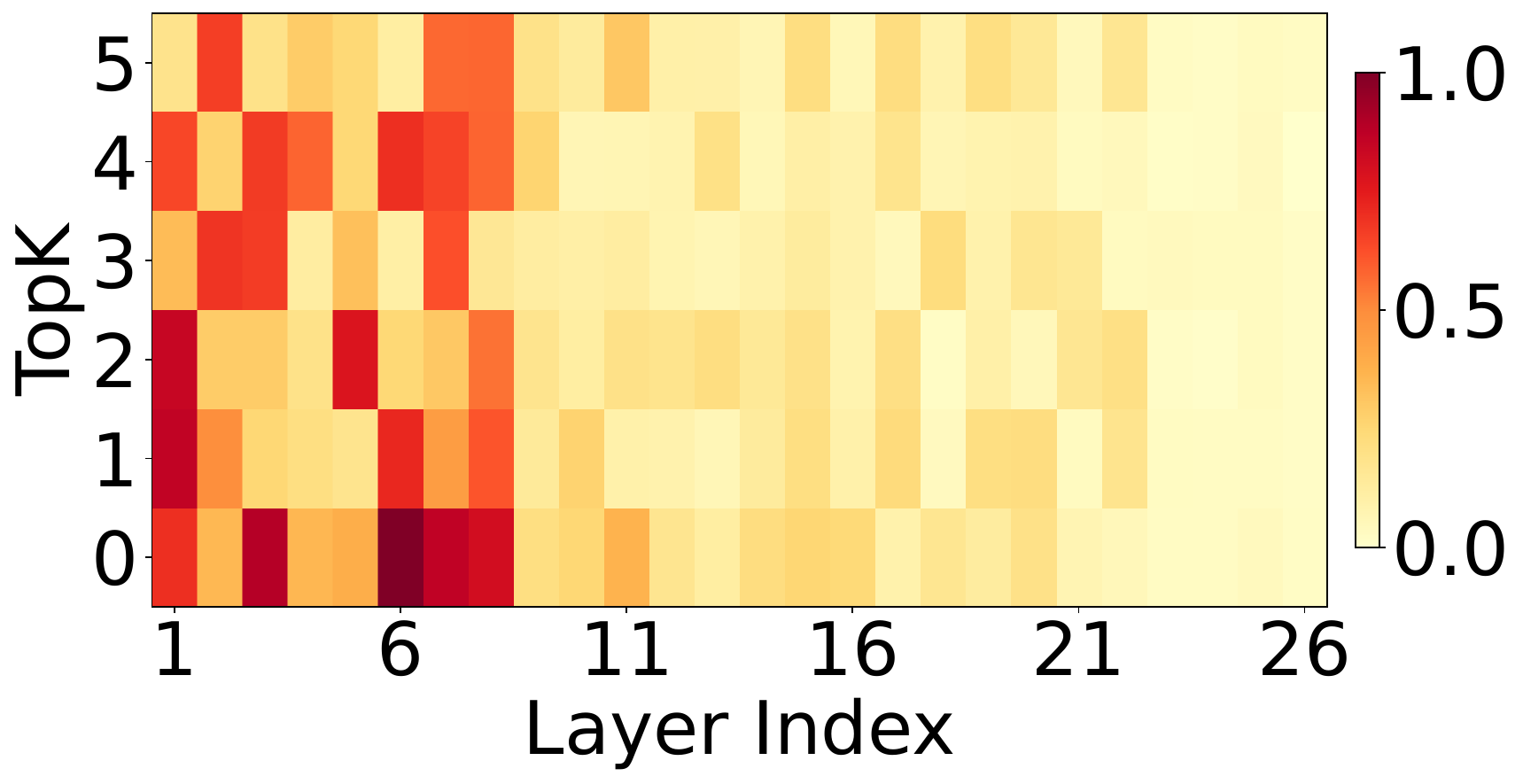}
  \end{center}
  \caption{Routing capacity reduction sensitivity of Kimi-VL-A3B-Instruct. Larger values indicate greater sensitivity. As detailed in Eq.~\eqref{eq:js_distance}.}
  \label{fig:Kimi_heatmap}
\end{figure}

To examine whether the layer-level routing heterogeneity observed on Qwen3-VL-30B-A3B-Instruct is specific to a particular model architecture, we further perform the same sensitivity profiling analysis on Kimi-VL-A3B-Instruct. As shown in Fig.~\ref{fig:Kimi_heatmap}, Kimi-VL-A3B-Instruct exhibits a qualitatively similar layer-dependent sensitivity pattern. Earlier MoE layers are generally more sensitive to routing capacity reduction, whereas many later layers tolerate substantially more aggressive reduction with relatively small changes in the output distribution.

Importantly, the sensitivity pattern is not determined solely by layer depth: different layers still exhibit distinct responses as the routing capacity decreases. This observation further supports the use of model-specific sensitivity profiling rather than a fixed depth-based routing schedule. Together with the Qwen3-VL results in Fig.~\ref{fig:Qwen3_heterogeneity} \textit{Left}, the analysis indicates that pronounced layer-level routing heterogeneity is present across the two evaluated MoE-based MLLMs.

\section{Additional Token-level Heterogeneity Analysis on Qwen3-VL-30B-A3B-Instruct}
\label{app:token_heterogeneity}

\begin{figure}[th]
  \begin{center}
  \includegraphics[width=0.95\linewidth]{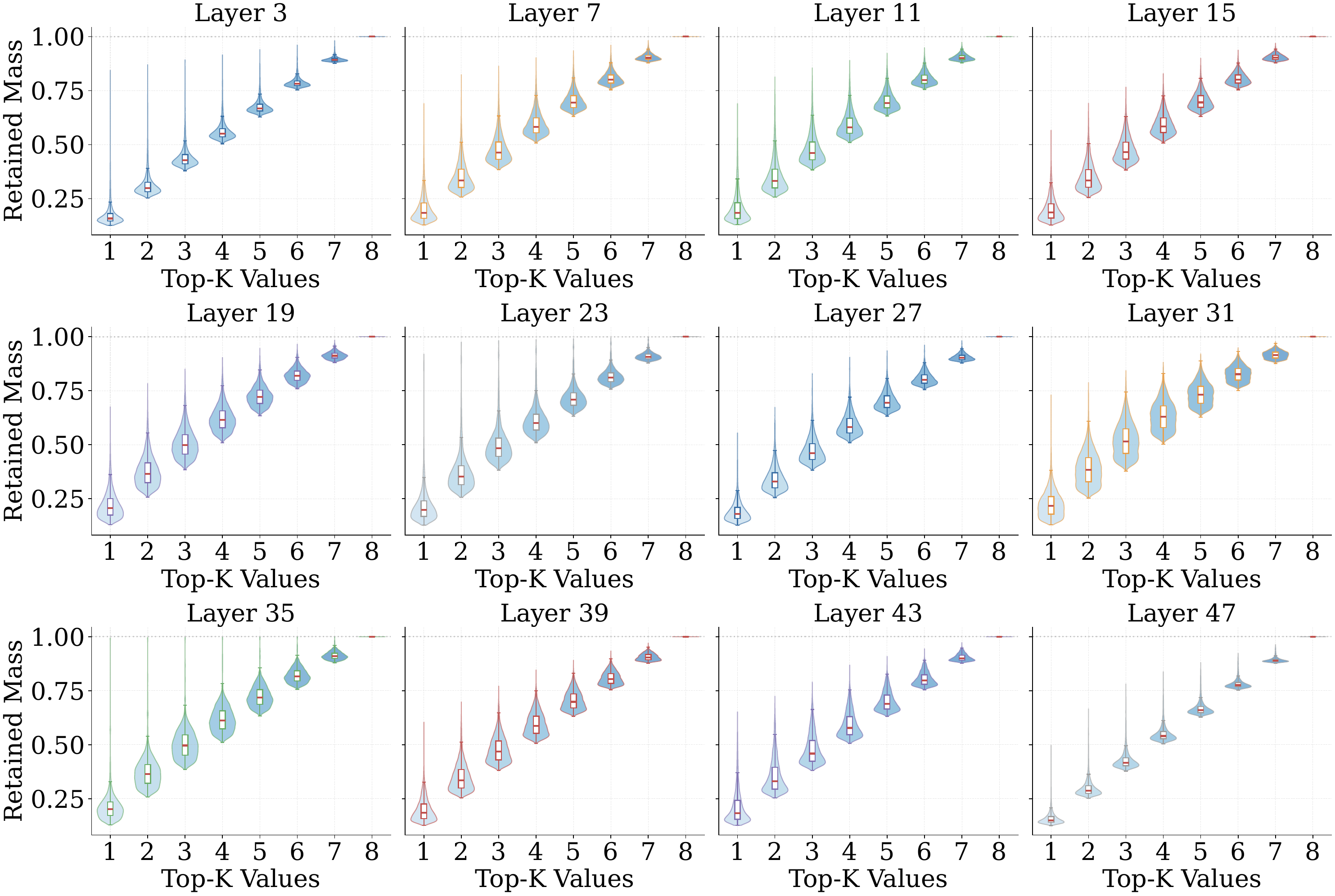}
  \end{center}
  \caption{Distribution of retained routing mass across visual tokens across layers of Qwen3-VL-30B-A3B-Instruct. Retained routing mass
is defined in Eq.~\eqref{eq:routing_mass}.}
  \label{fig:Qwen3_multi_layer_token_hetergeneity}
\end{figure}

Fig.~\ref{fig:Qwen3_multi_layer_token_hetergeneity} extends the token-level analysis in Fig.~\ref{fig:Qwen3_heterogeneity} \textit{Right} to additional MoE layers spanning different depths of Qwen3-VL-30B-A3B-Instruct. Across these layers, visual tokens consistently exhibit a broad distribution of retained routing mass under the same Top-$K$ value. In particular, some tokens concentrate most of their routing mass on only a small number of experts, whereas others require substantially more experts to retain a comparable fraction of routing mass.

The phenomenon is therefore not restricted to the two representative layers visualized in the main paper. Although the detailed distributions vary across layers, substantial within-layer token-level heterogeneity persists from earlier to later MoE layers. These results further motivate allocating each layer's expert budget adaptively among visual tokens instead of enforcing the same routing capacity for every token.

\section{Baseline Implementation Details}
\label{app:baseline_details}

\paragraph{Ascend and Descend.}
Ascend and Descend use the same total visual-token routing budget as M$^3$MoE. Given a target budget, we first construct a smooth layer-wise Top-$K$ distribution over $\{0,\ldots,K_{\max}\}$ such that the sum of Top-$K$ values exactly equals the target budget. The layer counts for different Top-$K$ values are kept approximately balanced, and neighboring capacity levels differ by at most one. Ascend places these Top-$K$ values in non-decreasing order with layer depth, while Descend reverses the ordering. Therefore, both baselines have identical overall capacity distributions and differ only in whether larger routing capacities are assigned to shallower or deeper layers.

\paragraph{Alloc-MoE.}
Alloc-MoE was originally proposed for text-only MoE LLMs and adaptively allocates expert-activation capacity across both layers and tokens. To evaluate its transferability to multimodal MoE inference, we preserve its original allocation mechanisms while restricting capacity reduction to visual tokens. We use GQA as the calibration dataset for sensitivity profiling and follow the original allocation-isolated profiling strategy. At the token level, we follow the original Alloc-MoE allocation scheme and set $K_{\mathrm{base}}=1$ for the Average-$K$ settings of $\bar{K}=2$ and $\bar{K}=1$, guaranteeing one expert activation for each visual token before distributing the remaining layer-wise budget according to routing scores. Under the extremely sparse setting of $\bar{K}=0.5$, where such a minimum activation constraint would exceed the target budget, we instead set $K_{\mathrm{base}}=0$ to make sub-unit average routing capacity feasible. For fair comparison, the total visual-token expert budget is matched to the corresponding Average-$K$ setting of M$^3$MoE, while the routing configuration of text tokens remains unchanged.

\paragraph{FastMMoE.}
We adopt the expert-activation reduction component of FastMMoE while disabling its routing-aware token pruning. Visual tokens before the reduction boundary $l_v$ retain the default routing capacity $K_{\max}$, whereas subsequent layers use fewer routed experts selected by the largest routing probabilities; text tokens always retain the default routing capacity, and shared experts, when present, remain fully activated. To ensure exact budget matching, especially under the extremely sparse Average-$K=0.5$ setting, we use a boundary-based allocation in which shallow layers keep $K_{\max}$, sufficiently deep layers use $K=0$, and the entire residual budget is assigned to the boundary layer. This preserves FastMMoE's layer-wise reduction principle while matching the prescribed visual-token expert budget exactly.

\paragraph{MoDES.}
We adapt MoDES to reduce expert activations only for visual tokens, retaining its original scoring mechanism that combines global layer-wise importance with token-level expert importance. Using GQA for offline profiling, we collect the resulting visual-token expert scores and select a skipping threshold for each target Average-$K$ to match the corresponding M$^3$MoE budget as closely as possible on the calibration set. During inference, the threshold remains fixed, and experts selected by the default router are skipped when their combined scores fall below it. Text-token routing remains unchanged. This is approximate budget matching: realized inference activations may differ from the calibration target. Appendix~\ref{app:additional_budgets} reports actual budgets and distinguishes visual-only threshold calibration from the original joint text/visual search.

\section{Additional Results on Qwen3-VL}
\label{app:qwen3_results}

\begin{table}[ht]
\caption{Performance on Qwen3-VL across different Average-$K$ settings.}
\label{tab:main_results_Qwen3}
\begin{center}
\resizebox{\linewidth}{!}{%
\begin{tabular}{l|c@{\hspace{5pt}}c@{\hspace{5pt}}c@{\hspace{5pt}}c@{\hspace{5pt}}c@{\hspace{12pt}}c@{\hspace{10pt}}c@{\hspace{3pt}}c|c}
\toprule
\textbf{Method} & \textbf{TextVQA} & \textbf{ChartQA} & \textbf{MMStar} & \textbf{MMBench} & \textbf{MME} & \textbf{AI2D} & \textbf{DocVQA} & \textbf{OCRBench} & \textbf{Avg.(\%) $\uparrow$} \\
\midrule
\textit{K=8 (Default)} & 83.57 & 84.84 & 60.02 & 86.94 & 2499 & 86.14 & 92.34 & 83.20 & 100.00 \\
\midrule
\multicolumn{10}{c}{\textit{$\bar{K}=2$ (Skip 75\% Visual Expert Activations)}} \\
\midrule
Uniform & 81.55 & \underline{82.24} & 58.13 & 85.57 & 2419 & 84.33 & 91.21 & 76.60 & 96.92 \\
Ascend & 79.52 & 73.32 & 53.84 & 82.56 & 2130 & 81.61 & 86.86 & 75.60 & 91.39 \\
Descend & 80.44 & 77.12 & 58.03 & 85.57 & \underline{2432} & 84.75 & \underline{91.47} & 78.60 & 96.44 \\
FastMMoE & 78.70 & 71.00 & 55.54 & 84.79 & 2284 & 83.06 & 88.13 & 75.40 & 92.73 \\
Alloc-MoE & \underline{81.76} & 80.36 & 57.36 & 85.57 & 2376 & 84.26 & 90.35 & \underline{79.60} & 96.62 \\
MoDES & 81.25 & 80.20 & \underline{58.40} & \underline{85.74} & 2428 & \underline{85.36} & 91.40 & 79.40 & \underline{97.29} \\
M$^3$MoE & \textbf{82.24} & \textbf{83.92} & \textbf{58.96} & \textbf{85.83} & \textbf{2463} & \textbf{85.52} & \textbf{92.32} & \textbf{82.20} & \textbf{98.86 {\footnotesize(+1.57)}} \\
\midrule
\multicolumn{10}{c}{\textit{$\bar{K}=1$ (Skip 87.5\% Visual Expert Activations)}} \\
\midrule
Uniform & 80.79 & 71.72 & \underline{57.84} & 84.57 & 2269 & 83.68 & 90.04 & 75.60 & 93.90 \\
Ascend & 76.81 & 66.80 & 54.36 & 81.96 & 2135 & 80.89 & 83.27 & 72.10 & 88.96 \\
Descend & 77.77 & 69.64 & 54.86 & 83.42 & 2253 & 82.21 & 84.86 & 74.80 & 91.24 \\
FastMMoE & 75.98 & 66.92 & 54.09 & 82.99 & 2172 & 81.19 & 83.88 & 72.10 & 89.25 \\
Alloc-MoE & \underline{80.89} & 77.44 & 55.98 & \underline{85.22} & 2313 & 83.35 & \underline{90.27} & \underline{78.10} & 95.04 \\
MoDES & 80.68 & \underline{78.48} & 57.35 & 84.51 & \underline{2358} & \underline{84.10} & 88.72 & 77.10 & \underline{95.32} \\
M$^3$MoE & \textbf{81.61} & \textbf{81.44} & \textbf{58.63} & \textbf{85.91} & \textbf{2421} & \textbf{85.04} & \textbf{92.64} & \textbf{79.70} & \textbf{97.73 {\footnotesize(+2.41)}} \\
\midrule
\multicolumn{10}{c}{\textit{$\bar{K}=0.5$ (Skip 93.75\% Visual Expert Activations)}} \\
\midrule
Ascend & 74.99 & 64.84 & 54.16 & 80.30 & 2115 & 80.93 & 80.89 & 70.90 & 87.52 \\
Descend & 75.98 & 67.20 & 53.97 & 82.73 & 2166 & 81.22 & 84.25 & 72.90 & 89.38 \\
FastMMoE & 74.99 & 65.65 & 53.61 & 82.39 & 2142 & 81.38 & 82.24 & 71.60 & 88.31 \\
Alloc-MoE & \underline{79.24} & \underline{73.60} & 55.65 & \underline{84.28} & \underline{2264} & \underline{83.16} & \underline{88.91} & \underline{76.10} & \underline{93.26} \\
MoDES & 77.16 & 71.68 & \underline{56.38} & 83.51 & 2199 & 83.06 & 86.75 & 73.80 & 91.73 \\
M$^3$MoE & \textbf{80.79} & \textbf{77.56} & \textbf{57.94} & \textbf{85.40} & \textbf{2399} & \textbf{84.78} & \textbf{91.07} & \textbf{78.40} & \textbf{96.27 {\footnotesize(+3.01)}} \\
\bottomrule
\end{tabular}%
}
\end{center}
\end{table}

To further evaluate the generalizability of M$^3$MoE across different MoE-based MLLM architectures, we conduct the same comparison on Qwen3-VL. Tab.~\ref{tab:main_results_Qwen3} reports the complete results under the same Average-$K$ settings and routing-budget protocol used in the main experiments.

Consistent with the observations on Kimi-VL, M$^3$MoE achieves the highest average normalized performance across all evaluated capacity budgets. Specifically, it outperforms the strongest competing baseline by 1.57\%, 2.41\%, and 3.01\% at $\bar{K}=2$, $1$, and $0.5$, respectively. Even under the most aggressive routing capacity reduction at $\bar{K}=0.5$, M$^3$MoE retains 96.27\% of the default model performance.

The performance margin also increases as the routing budget becomes more constrained, exhibiting a trend consistent with that observed on Kimi-VL. Moreover, M$^3$MoE maintains its advantage over heuristic allocation strategies, Alloc-MoE, FastMMoE, and MoDES across the evaluated settings. These results provide additional evidence that the effectiveness of sensitivity-guided layer allocation and routing-weight-based token-level redistribution is not specific to a particular model architecture, but generalizes across different MoE-based MLLMs.

\section{Efficient Prefill Implementation}
\label{app:prefill_impl}

We apply the following system-level optimizations to translate the reduced
MoE computation into actual prefill speedups. \textbf{(i)~Sparse expert
execution.} The layer-wise budget and the token--expert selection are
materialized as routing masks, so experts that receive no tokens are never
executed and their outputs are directly written as zeros, with no dispatch or
kernel launch. \textbf{(ii)~Lightweight routing.} A customized gate performs
top-$K$ selection only over the retained experts and writes the sparse weights
in a single pass, avoiding the full score materialization and scatter of the
default router, while remaining numerically equivalent to it.
\textbf{(iii)~Fused expert computation.} All activated experts of a layer are
computed by two Triton grouped GEMM kernels (gate/up projection with SiLU and
down projection) plus one deterministic token-reduction kernel; the
expert-to-tile metadata is built entirely on the GPU with no host
synchronization.

\section{Detailed Results of Visual and Text Routing Reduction}
\label{app:token_type_ablation}

To further analyze the sensitivity of different token types to routing capacity reduction, we report the complete per-benchmark results on Kimi-VL. For each reduced token type, its routing capacity is changed from the default $K=6$ to $K=1$, while the other token type retains the default routing capacity. This experiment is intended to compare the sensitivity of visual and text routing under the same per-token Top-$K$ reduction, rather than to match the total number of expert activations across configurations.

\begin{table}[ht]
\caption{
Per-benchmark results of routing-capacity reduction on different token types in Kimi-VL. The default routing capacity is $K=6$. In ``Visual only'' and ``Text only'', only the corresponding token type is reduced to Top-1, while the other retains the default capacity. ``Visual + Text'' reduces both token types to Top-1. Bold denotes the best result among three settings.
}
\label{tab:token_type_detailed}
\begin{center}
\resizebox{\linewidth}{!}{%
\begin{tabular}{l|c@{\hspace{5pt}}c@{\hspace{5pt}}c@{\hspace{5pt}}c@{\hspace{5pt}}c@{\hspace{12pt}}c@{\hspace{10pt}}c@{\hspace{3pt}}c|c}
\toprule
\textbf{Setting}
& \textbf{TextVQA}
& \textbf{ChartQA}
& \textbf{MMStar}
& \textbf{MMBench}
& \textbf{MME}
& \textbf{AI2D}
& \textbf{DocVQA}
& \textbf{OCRBench}
& \textbf{Avg.(\%)} \\
\midrule

Default ($K=6$)
& 88.70
& 89.44
& 49.55
& 83.33
& 2201
& 83.61
& 97.78
& 83.60
& 100.00 \\

\midrule

\makecell[l]{Visual only\\ \hspace{1em}($K_v=1$)}
& 83.16
& 84.68
& \textbf{47.12}
& \textbf{81.69}
& \textbf{2101}
& \textbf{81.90}
& 94.17
& 74.50
& \textbf{95.05} \\

\makecell[l]{Text only\\ \hspace{1em}($K_t=1$)}
& \textbf{86.35}
& \textbf{84.88}
& 46.26
& 60.40
& 1770
& 70.79
& \textbf{96.60}
& \textbf{83.10}
& 90.17 \\

\makecell[l]{Visual + Text\\ \hspace{1em}($K_v=K_t=1$)}
& 83.14
& 81.20
& 45.36
& 59.19
& 1698
& 68.65
& 92.24
& 79.20
& 86.93 \\

\bottomrule
\end{tabular}
}
\end{center}
\end{table}

Reducing visual-token routing preserves substantially more overall performance than reducing text-token routing. In particular, the gap is large on MMBench, MME, and AI2D, while visual-only reduction remains close to the default model on most benchmarks. These results support our design choice of preserving the original routing capacity for text tokens and concentrating routing-capacity reduction on visual tokens.

\section{Dynamic-Programming Allocation}
\label{app:dp_details}

Since LSP provides the complete sensitivity profile $S_{l,k}$ for every MoE layer and candidate routing capacity, a natural alternative to SLA is to directly optimize the discrete layer-wise capacities using these profiles. We therefore construct a dynamic-programming (DP) allocator that searches for the capacity assignment with the minimum accumulated profiled sensitivity under the same global routing budget. This experiment examines whether directly optimizing the fine-grained LSP measurements yields a better layer-wise allocation than the aggregated sensitivity signal used by SLA.

\begin{table}[th]
\caption{
Per-benchmark comparison between dynamic-programming allocation and SLA on Qwen3-VL. Both methods use the same LSP sensitivity profiles and visual-token routing budgets, with TAR disabled. The better result between the two allocation strategies is highlighted in bold for each budget.
}
\label{tab:dp_comparison}
\begin{center}
\resizebox{\linewidth}{!}{%
\begin{tabular}{l|c@{\hspace{5pt}}c@{\hspace{5pt}}c@{\hspace{5pt}}c@{\hspace{5pt}}c@{\hspace{12pt}}c@{\hspace{10pt}}c@{\hspace{3pt}}c|c}
\toprule
\textbf{Method} & \textbf{TextVQA} & \textbf{ChartQA} & \textbf{MMStar} & \textbf{MMBench} & \textbf{MME} & \textbf{AI2D} & \textbf{DocVQA} & \textbf{OCRBench} & \textbf{Avg.(\%) $\uparrow$} \\
\midrule
\textit{$K=8$ (Default)} & 83.57 & 84.84 & 60.02 & 86.94 & 2499 & 86.14 & 92.34 & 83.20 & 100.00 \\
\midrule
\multicolumn{10}{c}{\textit{$\bar{K}=2$ (Skip 75\% Visual Expert Activations)}} \\
\midrule
DP & \textbf{82.41} & \textbf{82.84} & \textbf{59.29} & 85.65 & 2407 & 85.14 & 92.17 & 81.70 & 98.34 \\
SLA & 81.92 & 82.72 & 58.88 & \textbf{86.43} & \textbf{2468} & \textbf{85.72} & \textbf{92.30} & \textbf{82.10} & \textbf{98.74 \footnotesize{(+0.40)}} \\
\midrule
\multicolumn{10}{c}{\textit{$\bar{K}=1$ (Skip 87.5\% Visual Expert Activations)}} \\
\midrule
DP & \textbf{81.46} & \textbf{80.56} & 57.58 & 84.36 & 2308 & 84.16 & 91.24 & 79.20 & 96.18 \\
SLA & 81.16 & 80.40 & \textbf{58.57} & \textbf{85.40} & \textbf{2411} & \textbf{84.88} & \textbf{91.84} & \textbf{80.00} & \textbf{97.29 \footnotesize{(+1.11)}} \\
\midrule
\multicolumn{10}{c}{\textit{$\bar{K}=0.5$ (Skip 93.75\% Visual Expert Activations)}} \\
\midrule
DP & 79.72 & 76.12 & 55.85 & 83.08 & 2151 & 82.25 & 89.49 & 76.30 & 92.99 \\
SLA & \textbf{80.31} & \textbf{76.76} & \textbf{56.87} & \textbf{85.48} & \textbf{2323} & \textbf{84.16} & \textbf{90.85} & \textbf{77.50} & \textbf{95.23 \footnotesize{(+2.24)}} \\
\bottomrule
\end{tabular}%
}
\end{center}
\end{table}

\paragraph{Implementation Details.}
Given the LSP sensitivity profiles, the DP allocator solves
\begin{equation}
\begin{aligned}
\min_{\{k_l\}_{l=1}^{L}} \quad
& \sum_{l=1}^{L} S_{l,k_l} \\
\text{s.t.}\quad
& \sum_{l=1}^{L} k_l = \mathcal{B},
\qquad
0 \leq k_l \leq K_{\max},
\end{aligned}
\label{eq:dp_allocation}
\end{equation}
where $S_{l,K_{\max}}=0$ and $\mathcal{B}$ denotes the target global routing-capacity budget.
The DP state records the minimum accumulated sensitivity after assigning a given amount of routing capacity to the first several MoE layers. At each layer, all candidate capacities $k_l \in \{0,\ldots,K_{\max}\}$ are considered, and the final layer-wise assignment is recovered by backtracking from the state corresponding to $\mathcal{B}$. Thus, DP obtains the exact optimum of the additive objective in Eq.~\eqref{eq:dp_allocation}.
For a controlled comparison, DP and SLA use exactly the same LSP sensitivity profiles and the same global visual-token routing budgets. TAR is disabled for both methods so that the experiment isolates only the effect of layer-wise capacity allocation.

\paragraph{Results and Discussion.}
As shown in Tab.~\ref{tab:dp_comparison}, SLA consistently achieves higher normalized average performance than the DP allocator across all three routing budgets. The margin increases as the routing capacity becomes more constrained, from +0.40\% at $\bar{K}=2$ to +1.11\% at $\bar{K}=1$ and +2.24\% at $\bar{K}=0.5$.
The per-benchmark results reveal the same trend. SLA outperforms DP on five of the eight benchmarks at $\bar{K}=2$ and six at $\bar{K}=1$. Under the most aggressive setting, $\bar{K}=0.5$, SLA achieves higher performance on all eight benchmarks. Therefore, the growing advantage under aggressive sparsity is broadly distributed across tasks rather than being dominated by a single benchmark.

Interestingly, DP is the exact optimizer of the additive objective defined by the independently profiled sensitivities, yet its resulting allocation is consistently inferior to SLA in end-to-end evaluation. This discrepancy suggests that the isolated sensitivity measurements $S_{l,k}$ are not strictly additive when routing capacities are reduced simultaneously across multiple layers. In particular, interactions among layer-wise perturbations can cause an allocation that is optimal under the summed profiling objective to become suboptimal after all reductions are applied jointly.

SLA instead compresses each layer's sensitivity profile into a layer-level importance signal and performs proportional budget allocation. Although this does not explicitly optimize the discrete additive objective, the aggregated signal appears less sensitive to errors introduced by the independence assumption in layer-wise profiling. The increasingly large gap under smaller routing budgets further suggests that such cross-layer interactions become more consequential as sparsity becomes more aggressive.

\section{Allocation Components and the Relation to Alloc-MoE}
\label{app:additional_components}

Alloc-MoE~\citep{liu-etal-2026-alloc} is the closest methodological predecessor: both methods allocate expert capacity across layers and tokens. The layer-level designs differ in their profiling intervention and allocation criterion. Alloc-L profiles perplexity in an allocation procedure that constrains deeper layers to Top-1. LSP instead independently reduces visual-token routing capacity in one target layer, keeps the other layers at their default capacities, and measures JS divergence in the first generated token's predictive distribution. Its sensitivity signal measures fidelity to the original predictive distribution and does not require reference answers.

Alloc-L uses dynamic programming to minimize accumulated sensitivity costs, whereas SLA aggregates each layer's sensitivity across reduction levels and performs capped, budget-preserving proportional allocation. Isolated perturbation scores need not be additive under simultaneous reduction of multiple layers. The controlled comparison in Appendix~\ref{app:dp_details}, using the same JS profiles and disabling token redistribution, gives SLA gains of 0.40, 1.11, and 2.24 percentage points at $\bar K_v=2,1,0.5$, respectively.

\begin{table}[!htbp]
\centering
\caption{Component substitutions on Kimi-VL. All configurations preserve default text routing and use the same total visual-token expert budget. Entries are normalized average performance (\%).}
\label{tab:additional_components}
\small
\setlength{\tabcolsep}{8pt}
\begin{tabular}{llrrr}
\toprule
Layer allocation & Token allocation & $\bar K_v=2$ & $\bar K_v=1$ & $\bar K_v=0.5$ \\
\midrule
Alloc-L & Alloc-T & 97.89 & 92.18 & 86.59 \\
LSP+SLA & Alloc-T & 99.33 & 97.32 & 95.60 \\
Alloc-L & TAR & 98.15 & 92.26 & 86.71 \\
LSP+SLA & TAR & \textbf{99.69} & \textbf{98.39} & \textbf{97.17} \\
\bottomrule
\end{tabular}
\end{table}

Table~\ref{tab:additional_components} evaluates the layer and token components jointly. Alloc-T uses the same minimum-capacity setting under both layer allocators, including $K_{\mathrm{base}}=0$ at $\bar K_v=0.5$. Replacing Alloc-L with LSP+SLA while retaining Alloc-T improves performance by 1.44, 5.14, and 9.01 percentage points. Replacing Alloc-T with TAR under Alloc-L gives gains of 0.26, 0.08, and 0.12 points; under LSP+SLA, the corresponding gains are 0.36, 1.07, and 1.57 points. These substitutions identify the layer-level branch as the larger contributor in this comparison, with additional gains from token redistribution.

LSP quantifies tolerance to routing-capacity reduction under its profiling conditions, rather than intrinsic duplication of expert functions. Low sensitivity can reflect a small routed-branch contribution, limited specialization, or downstream compensation. The profiling signal does not distinguish these mechanisms.

\section{Retained Routing Mass and Token Coverage}
\label{app:additional_coverage}

TAR preserves the coefficients normalized over the original Top-$K_{\max}$ candidates, together with the model-specific routing scale; it does not renormalize after removing assignments. A token assigned no routed experts has zero routed-expert contribution. Its shared-expert contribution, when present, and residual connection remain active: the residual MoE update is $h_t+s_t$ for Kimi-VL and $h_t$ for Qwen3-VL. The token remains in the sequence and participates in subsequent attention.

\paragraph{A local truncation-error surrogate.}
For fixed inputs to a layer, let $y_t$ and $\tilde y_t$ be the original and truncated routed outputs, and let $R_t$ denote retained normalized routing mass. Under a common layer-wise bound $\|E_j(x_t)\|\leq C_l$, with any fixed routing scale absorbed into the bound,
\begin{equation}
\sum_{t\in\mathcal V}\|y_t-\tilde y_t\|
\leq C_l\sum_{t\in\mathcal V}(1-R_t)
= C_l\left(N_v-\sum_{t\in\mathcal V}R_t\right).
\label{eq:additional_mass_bound}
\end{equation}
Maximizing total retained mass therefore minimizes this aggregate upper bound on local routed-output truncation error. It does not guarantee sufficient coverage for each token or optimal downstream task accuracy. Under a tight budget, concentrated routing weights can be prioritized while tokens with dispersed weights receive no routed experts.

\paragraph{Coverage-aware allocation.}
We compare TAR's objective $\max_{\mathcal A}\sum_{t\in\mathcal V}R_t$ with
\begin{equation}
\max_{\mathcal A}\ \sum_{t\in\mathcal V}
\sqrt{R_t},
\qquad
R_t=\sum_{j:(t,j)\in\mathcal A}\hat w_{t,j},
\label{eq:additional_coverage_objective}
\end{equation}
under identical SLA layer budgets and total activation constraints. The concave square root gives larger marginal gains to tokens with lower current retained mass. Token statistics below are restricted to positive-budget MoE layers, where token allocation is active; fixed zero-budget layers are excluded.

\begin{table}[!htbp]
\centering
\caption{Retained-mass versus coverage-aware allocation under the same SLA budgets. Quality is normalized average performance; zero-expert ratio, bottom-10\% retained mass, and mean retained mass are percentages over the positive-budget-layer analysis.}
\label{tab:additional_coverage}
\small
\setlength{\tabcolsep}{6pt}
\begin{tabular}{clrrrr}
\toprule
$\bar K_v$ & Objective & Quality & \makecell{Zero-expert\\ratio} & \makecell{Bottom-10\%\\mass} & \makecell{Mean\\mass} \\
\midrule
2 & Coverage-aware & 99.45 & 0 & 21.10 & 55.75 \\
  & Original TAR & 99.69 & 7.33 & 5.79 & 56.14 \\
\midrule
1 & Coverage-aware & 97.99 & 0 & 20.88 & 39.16 \\
  & Original TAR & 98.39 & 12.96 & 0 & 39.84 \\
\midrule
0.5 & Coverage-aware & 95.85 & 0 & 20.49 & 30.56 \\
    & Original TAR & 97.17 & 19.98 & 0 & 31.41 \\
\bottomrule
\end{tabular}
\end{table}

Coverage-aware allocation eliminates zero-routed-expert tokens within the analyzed positive-budget layers and improves lower-tail retained mass. Its mean retained mass decreases by 0.39, 0.68, and 0.85 percentage points, while its normalized task performance is lower by 0.24, 0.40, and 1.32 points, respectively. Better coverage does not necessarily improve task performance: retained mass is a proxy that does not capture token-specific downstream importance. TAR prioritizes aggregate mass preservation and does not ensure extra activations for every token with dispersed routing weights.

\section{Baseline Scope and Actual Activation Budgets}
\label{app:additional_budgets}

The main routing comparison restricts capacity reduction to visual tokens and preserves default text routing. FastMMoE~\citep{fastmmoe} retains expert reduction but disables routing-aware token pruning. Alloc-MoE preserves sensitivity profiling and dynamic-programming allocation while reducing only visual-token capacity; $K_{\mathrm{base}}=0$ makes the sub-unit budget feasible. MoDES~\citep{Huang_2026_CVPR_modes} retains its global/local importance scoring, offline calibration, and frozen-threshold inference, with skipping restricted to visual tokens.

Uniform, Ascend, Descend, and the adapted FastMMoE and Alloc-MoE use explicit allocations that preserve the total visual-token activation count. MoDES instead uses an offline-calibrated frozen threshold, so its evaluation-time budget varies with the input. Table~\ref{tab:additional_actual_budgets} reports its realized Kimi-VL budgets; MoDES is approximately, rather than exactly, budget-matched.

\begin{table}[!htbp]
\centering
\caption{Measured average visual-token routed-expert activations of MoDES on Kimi-VL. The two panels list the same three target budgets.}
\label{tab:additional_actual_budgets}
\small
\setlength{\tabcolsep}{10pt}
\begin{tabular}{crrrr}
\toprule
Target $\bar K_v$ & TextVQA & ChartQA & MMStar & MMBench \\
\midrule
2   & 2.0240 & 1.9327 & 1.9799 & 2.0003 \\
1   & 1.0132 & 0.9634 & 0.9833 & 1.0004 \\
0.5 & 0.4829 & 0.5190 & 0.4980 & 0.4988 \\
\midrule
Target $\bar K_v$ & MME & AI2D & DocVQA & OCRBench \\
\midrule
2   & 2.0183 & 1.9666 & 1.9644 & 1.9678 \\
1   & 1.0333 & 0.9600 & 0.9543 & 0.9601 \\
0.5 & 0.4779 & 0.4860 & 0.4978 & 0.5011 \\
\bottomrule
\end{tabular}
\end{table}

The largest relative deviation is 4.57\% on DocVQA at $\bar K_v=1$. We reevaluate original baseline components and routing scopes on Qwen3-VL using the same eight benchmarks and full-model normalization baseline (Table~\ref{tab:additional_original_scopes}). The configurations are calibrated offline toward a common total prefill routing-budget target, using M$^3$MoE's realized $B_{\mathrm{total}}=2.536$ at $\bar K_v=2$ as the reference. FastMMoE retains expert reduction and token pruning, Alloc-MoE permits all-token reduction, and jointly searched MoDES permits both text and visual skipping; their visual-only adaptations preserve default text routing. Actual evaluation-time budgets can deviate from the calibration target.

We report realized prefill routing budgets $B_v$, $B_t$, and $B_{\mathrm{total}}$ as average routed-expert activations per original token per MoE layer for visual tokens, text tokens, and their union, respectively. Let $A_v,A_t$ be the corresponding activation counts across all $L$ MoE layers, and let $N_v,N_t$ be the original, unpruned token counts pooled over the evaluation inputs. Then
\begin{equation}
B_v=\frac{A_v}{LN_v},\qquad
B_t=\frac{A_t}{LN_t},\qquad
B_{\mathrm{total}}=\frac{A_v+A_t}{L(N_v+N_t)}
=\frac{N_vB_v+N_tB_t}{N_v+N_t}.
\label{eq:additional_prefill_budgets}
\end{equation}
Pruned visual tokens contribute zero activations in subsequent layers but remain in the original denominator. The overall budget is thus weighted by original modality counts, rather than an unweighted mean of $B_v$ and $B_t$. These statistics cover prefill routing, not decoding, total model FLOPs, or wall-clock latency.

\begin{table}[!htbp]
\centering
\caption{Qwen3-VL normalized average performance (\%) and realized prefill routing budgets after offline calibration toward M$^3$MoE's total-budget reference $B_{\mathrm{total}}=2.536$. Baseline components and routing scopes are listed explicitly; realized budgets need not equal the target. Budget entries are average routed-expert activations, shown to three decimal places.}
\label{tab:additional_original_scopes}
\small
\setlength{\tabcolsep}{4pt}
\begin{tabular}{lp{0.35\linewidth}rrrr}
\toprule
Method & Configuration & Perf.(\%) & $B_v$ & $B_t$ & $B_{\mathrm{total}}$ \\
\midrule
FastMMoE & Expert reduction and token pruning & 88.59 & 2.001 & 8.000 & 2.537 \\
FastMMoE & Expert reduction only & 92.73 & 2.000 & 8.000 & 2.536 \\
Alloc-MoE & All-token reduction & 91.66 & 2.540 & 2.555 & 2.541 \\
Alloc-MoE & Visual-only reduction & 96.62 & 2.000 & 8.000 & 2.536 \\
MoDES & Joint text/visual search & 98.26 & 2.218 & 7.770 & 2.714 \\
MoDES & Visual-only search & 97.29 & 1.979 & 8.000 & 2.517 \\
M$^3$MoE & Visual-only reduction & 98.86 & 2.000 & 8.000 & 2.536 \\
\bottomrule
\end{tabular}
\end{table}

At nearly identical total routing budgets (2.537 versus 2.536), FastMMoE with expert reduction only achieves 92.73\%, compared with 88.59\% for the full pipeline with token pruning, a difference of 4.14 percentage points. Alloc-MoE's visual-only adaptation achieves 96.62\% at $B_{\mathrm{total}}=2.536$, compared with 91.66\% at 2.541 for all-token reduction, a difference of 4.94 points. The Alloc-MoE comparison highlights the importance of modality-wise budget allocation and preserving text-token routing capacity at similar aggregate budgets.

Jointly searched MoDES achieves 98.26\% at $B_{\mathrm{total}}=2.714$, approximately 7.02\% above the reference target, while visual-only MoDES achieves 97.29\% at 2.517. This deviation reflects the approximate nature of frozen-threshold calibration. Within the controlled visual-only comparison, M$^3$MoE and adapted FastMMoE and Alloc-MoE have exactly matched realized routing budgets, while adapted MoDES is approximately matched. Among configurations with similar total routing budgets, M$^3$MoE achieves 98.86\%, exceeding FastMMoE configurations with and without token pruning by 10.27 and 6.13 points, all-token and visual-only Alloc-MoE by 7.20 and 2.26 points, and visual-only MoDES by 1.57 points.

The MoDES paper's 97.33\% retention aggregates 13 image/video benchmarks, whereas the 95.32\% result in our comparison aggregates eight image benchmarks. On five overlapping benchmarks, normalization by each study's own full Top-8 baseline gives 96.43\% and 95.23\%, respectively. These cross-study averages are not a matched-protocol reproduction. Original MoDES jointly searches text/visual thresholds $(q^*,p^*)$; the visual-only adaptation fixes text skipping to zero and searches $(0,p')$, which need not recover the joint operating point.

\section{Shared-Backend Prefill and Generation Latency}
\label{app:additional_efficiency}

To separate routing savings from execution optimizations, Default and M$^3$MoE use the same lightweight gating and Triton grouped-GEMM backend. The evaluation uses identical cached inputs on one H100 PCIe GPU, BF16, and FlashAttention~2, with $\bar K_v=0.5$. Four execution paths are randomly interleaved, with three warm-up runs and 20 synchronized measurements per path. The timed prefill interval starts from prepared multimodal embeddings and ends at final normalization.

\begin{table}[!htbp]
\centering
\caption{Prefill latency (ms) under original and shared optimized execution paths. Speedup compares Default with M$^3$MoE within the corresponding path; the original-path comparison is reported separately from the shared-backend routing comparison.}
\label{tab:additional_image_prefill}
\small
\setlength{\tabcolsep}{4pt}
\begin{tabular}{rr|rrr|rrr}
\toprule
\makecell{Visual\\tokens} & Batch &
\multicolumn{3}{c|}{Original paths} & \multicolumn{3}{c}{Shared optimized backend} \\
& & Default & M$^3$MoE & Speedup & Default & M$^3$MoE & Speedup \\
\midrule
256  & 1 & 140.6 & 107.8 & $1.30\times$ & 37.2 & 38.4 & $0.97\times$ \\
512  & 1 & 144.4 & 112.8 & $1.28\times$ & 42.0 & 39.5 & $1.06\times$ \\
1024 & 1 & 150.0 & 118.0 & $1.27\times$ & 53.2 & 43.8 & $1.21\times$ \\
2048 & 1 & 170.2 & 135.7 & $1.25\times$ & 80.8 & 60.3 & $1.34\times$ \\
512  & 2 & 161.8 & 132.0 & $1.23\times$ & 67.3 & 58.4 & $1.15\times$ \\
512  & 4 & 180.7 & 151.9 & $1.19\times$ & 90.1 & 70.9 & $1.27\times$ \\
512  & 8 & 226.3 & 197.7 & $1.14\times$ & 155.0 & 109.9 & $1.41\times$ \\
\bottomrule
\end{tabular}
\end{table}

Under the shared backend, speedup increases from $0.97\times$ to $1.34\times$ over 256--2048 visual tokens at batch 1, and from $1.06\times$ to $1.41\times$ over batches 1--8 at 512 tokens. At 256 tokens, routing overhead outweighs the saved expert work. At 512 tokens, latency savings grow from 2.5 to 45.1ms as batch size increases from 1 to 8. The original-path speedup decreases with workload size; the shared-backend results show that larger workloads better amortize routing overhead.

\paragraph{Video-derived prefill workloads.}
We also evaluate inputs from three VideoMMMU Perception cases at 4--32 frames and batches 1--8, using the same optimized gating and fused expert backend for Default and M$^3$MoE.

\begin{table}[!htbp]
\centering
\caption{Shared-backend prefill speedup on video-derived inputs. Each column gives frames and visual tokens per request.}
\label{tab:additional_video_prefill}
\small
\setlength{\tabcolsep}{9pt}
\begin{tabular}{crrrrr}
\toprule
Batch & \makecell{4 frames\\720 tokens} & \makecell{8 frames\\1,440 tokens} & \makecell{16 frames\\2,880 tokens} & \makecell{24 frames\\4,320 tokens} & \makecell{32 frames\\5,760 tokens} \\
\midrule
1 & $1.11\times$ & $1.23\times$ & $1.36\times$ & $1.39\times$ & $1.44\times$ \\
2 & $1.26\times$ & $1.38\times$ & $1.48\times$ & $1.49\times$ & $1.48\times$ \\
4 & $1.40\times$ & $1.51\times$ & $1.54\times$ & $1.51\times$ & $1.54\times$ \\
8 & $1.52\times$ & $1.58\times$ & $1.59\times$ & $1.57\times$ & $1.56\times$ \\
\bottomrule
\end{tabular}
\end{table}

All 20 settings show speedups of $1.11$--$1.59\times$. At batch 1, speedup rises from $1.11\times$ to $1.44\times$ as frames increase from 4 to 32. For at least 16 frames and batch at least 2, speedups are $1.48$--$1.59\times$, with small fluctuations across lengths. At 32 frames and batch 8, median prefill latency falls from 1,479.2 to 949.7ms ($1.56\times$). These measurements concern prefill, separately from the video task scores below.

\paragraph{Generation-length dependence.}
We measure backbone prefill and per-token backbone decoding within the same generation runs on 30 Kimi-VL evaluation questions, using a shared optimized backend (Table~\ref{tab:additional_generation}). Generated tokens retain default Top-$K$ routing.

\begin{table}[!htbp]
\centering
\caption{Backbone latency on 30 Kimi-VL questions. Decode is measured per generated token. The 32-token row is an estimate using prefill plus 31 decode steps, rather than a separate complete-generation timing measurement.}
\label{tab:additional_generation}
\small
\setlength{\tabcolsep}{10pt}
\begin{tabular}{lrrr}
\toprule
Stage & Default (ms) & M$^3$MoE (ms) & Reported speedup \\
\midrule
Prefill & 216.50 & 155.30 & $1.40\times$ \\
Decode per token & 35.81 & 35.89 & $1.00\times$ \\
Prefill + 1 decode step & 252.31 & 191.19 & $1.32\times$ \\
32-token estimate & 1,326.60 & 1,267.90 & $1.046\times$ \\
\bottomrule
\end{tabular}
\end{table}

With one decode step, prefill accounts for 85.8\% of Default's and 81.2\% of M$^3$MoE's backbone latency. Prefill saves 61.2ms, while per-token decode latency is essentially unchanged. For the 32-token estimate, prefill shares fall to 16.3\% and 12.2\%, and the estimated speedup is approximately $1.05\times$. Thus, prefill acceleration does not imply the same speedup for longer autoregressive generation.

\section{Video Understanding}
\label{app:additional_video}

We evaluate Qwen3-VL-30B-A3B-Instruct on 300 VideoMMMU~\citep{videommmu} questions in each of Perception, Comprehension, and Adaptation, using 32 frames and at most 1,024 generated tokens. Table~\ref{tab:additional_video_quality} reports category scores and normalized average performance relative to the full Top-8 model.

\begin{table}[!htbp]
\centering
\caption{VideoMMMU performance on three categories of 300 questions each. Avg.(\%) averages category-wise scores normalized by the corresponding full Top-8 score.}
\label{tab:additional_video_quality}
\small
\setlength{\tabcolsep}{7pt}
\begin{tabular}{clrrrr}
\toprule
$\bar K_v$ & Method & Perception & Comprehension & Adaptation & Avg.(\%) \\
\midrule
8 & Full Top-8 & 69.00 & 57.33 & 40.00 & 100.00 \\
\midrule
2 & Alloc-MoE & 68.00 & 49.67 & 36.67 & 92.29 \\
  & MoDES & 65.00 & 53.67 & 35.67 & 92.33 \\
  & M$^3$MoE & 68.67 & 56.67 & 38.33 & \textbf{98.07} \\
\midrule
1 & Alloc-MoE & 63.67 & 47.33 & 34.00 & 86.61 \\
  & MoDES & 65.67 & 51.67 & 34.67 & 90.66 \\
  & M$^3$MoE & 65.33 & 54.67 & 35.00 & \textbf{92.51} \\
\midrule
0.5 & Alloc-MoE & 63.67 & 47.33 & 36.33 & 88.55 \\
    & MoDES & 63.33 & 48.67 & 33.33 & 86.67 \\
    & M$^3$MoE & 65.67 & 52.00 & 33.00 & \textbf{89.46} \\
\bottomrule
\end{tabular}
\end{table}

M$^3$MoE has the highest normalized average across the three target budgets in this evaluation. At $\bar K_v=2$, it retains 98.07\% of full-model performance while removing 75\% of visual-token routed-expert activations. This is an aggregate comparison; individual category rankings can differ.

\section{Evaluation at the 122B Parameter Scale}
\label{app:additional_scale}

We extend the evaluation to Qwen3.5-122B-A10B, approximately four times the total parameter count of Qwen3-VL-30B-A3B. The 122B model has 48 MoE layers, each with 256 routed experts and one shared expert, and activates eight routed experts and one shared expert per token. We evaluate TextVQA, ChartQA, MMStar, MMBench, AI2D, and DocVQA. Capacity reduction preserves default text-token routing and targets the same average visual-token routed-expert budgets.

\begin{table}[!htbp]
\centering
\caption{Normalized average performance (\%) across six benchmarks on Qwen3.5-122B-A10B. MoDES targets the same nominal budgets but has input-dependent realized activations.}
\label{tab:additional_scale}
\small
\setlength{\tabcolsep}{13pt}
\begin{tabular}{lrrr}
\toprule
Method & $\bar K_v=2$ & $\bar K_v=1$ & $\bar K_v=0.5$ \\
\midrule
Uniform & 97.73 & 88.64 & --- \\
Ascend & 97.23 & 91.44 & 86.73 \\
Descend & 92.11 & 94.50 & 92.17 \\
FastMMoE & 92.22 & 88.79 & 88.25 \\
Alloc-MoE & 99.45 & 98.63 & 96.77 \\
MoDES & 99.75 & 98.80 & \textbf{97.52} \\
M$^3$MoE & \textbf{99.82} & \textbf{99.04} & 97.51 \\
\bottomrule
\end{tabular}
\end{table}

M$^3$MoE has the highest measured average at $\bar K_v=2$ and 1, retaining 99.82\% and 99.04\% while removing 75\% and 87.5\% of visual-token routed-expert activations. Its gains over Alloc-MoE at the three exactly matched budgets are 0.37, 0.41, and 0.74 percentage points.

MoDES's frozen thresholds realize average expert counts of 2.0064, 1.0456, and 0.5503, respectively; the other evaluated configurations meet their target budgets exactly. At $\bar K_v=0.5$, M$^3$MoE scores 97.51\%, compared with MoDES's 97.52\%, while using $1-0.5000/0.5503=9.14\%$ fewer visual-token routed-expert activations. The nearly equal aggregate scores therefore correspond to different actual activation counts.

Together with the evaluations on Kimi-VL-A3B-Instruct (16B) and Qwen3-VL-30B-A3B (30B), these results show that M$^3$MoE maintains competitive performance across the evaluated 16B, 30B, and 122B total-parameter scales. Its effectiveness across models with different sizes and MoE configurations demonstrates the generalization ability of the proposed visual-token routing allocation beyond a single model scale.

\clearpage
\subsection{Shared-Backend Prefill Efficiency}
\label{subsec:additional_scale_prefill}

We measure median prefill latency on Qwen3.5-122B-A10B using four H100 GPUs and batch size 1. Inputs are from VideoMMMU Perception, with 8--64 frames and 60 visual tokens per frame; generation is configured with \texttt{max\_new\_tokens=1}. Timing starts from prepared multimodal embeddings and ends at final backbone normalization, excluding visual encoding, the LM head, and autoregressive decoding. All configurations share FLA attention. The main comparison uses Full Top-8 with FLA and optimized MoE execution as the baseline for M$^3$MoE at $\bar K_v=2,1,0.5$. The FLA-only Full configuration retains the original MoE execution path and is included as an implementation reference.

\begin{table}[!htbp]
\centering
\caption{Median prefill latency (ms) on Qwen3.5-122B-A10B with four H100 GPUs and batch size 1. Every M$^3$MoE speedup is relative to Full Top-8 with FLA and optimized MoE execution. The FLA-only Full column is an implementation reference.}
\label{tab:additional_scale_prefill}
\small
\setlength{\tabcolsep}{4pt}
\begin{tabular}{r|rr|rr|rr|rr}
\toprule
Frames & \makecell{Full\\FLA only} & \makecell{Full\\FLA + opt. MoE} & \multicolumn{2}{c|}{M$^3$MoE $\bar K_v=2$} & \multicolumn{2}{c|}{M$^3$MoE $\bar K_v=1$} & \multicolumn{2}{c}{M$^3$MoE $\bar K_v=0.5$} \\
& (ms) & (ms) & (ms) & Speedup & (ms) & Speedup & (ms) & Speedup \\
\midrule
8  & 397.6 & 176.8 & 157.3 & $1.12\times$ & 146.6 & $1.21\times$ & 142.2 & $1.24\times$ \\
16 & 434.7 & 220.0 & 191.4 & $1.15\times$ & 176.4 & $1.25\times$ & 165.1 & $1.33\times$ \\
24 & 476.9 & 264.8 & 230.2 & $1.15\times$ & 213.4 & $1.24\times$ & 199.1 & $1.33\times$ \\
32 & 529.9 & 310.6 & 269.1 & $1.15\times$ & 249.0 & $1.25\times$ & 232.5 & $1.34\times$ \\
40 & 583.7 & 360.9 & 309.0 & $1.17\times$ & 287.3 & $1.26\times$ & 269.2 & $1.34\times$ \\
48 & 634.8 & 403.7 & 343.6 & $1.17\times$ & 320.6 & $1.26\times$ & 301.2 & $1.34\times$ \\
56 & 687.5 & 450.5 & 380.3 & $1.18\times$ & 355.1 & $1.27\times$ & 333.8 & $1.35\times$ \\
64 & 741.3 & 501.0 & 419.8 & $1.19\times$ & 393.0 & $1.27\times$ & 370.5 & $1.35\times$ \\
\bottomrule
\end{tabular}
\end{table}

Under the shared backend, speedups range from $1.12$--$1.19\times$ at $\bar K_v=2$, $1.21$--$1.27\times$ at $\bar K_v=1$, and $1.24$--$1.35\times$ at $\bar K_v=0.5$. All three budgets reduce latency at every evaluated frame count; speedups are larger at lower budgets and generally increase with frame count. At 64 frames, the last configuration reduces median prefill latency from 501.0 to 370.5ms, saving 130.5ms (26.0\%). Relative to FLA-only Full, the $\bar K_v=0.5$ speedup is $2.00$--$2.80\times$, while Full with optimized MoE execution alone is $1.48$--$2.25\times$ faster than FLA-only Full. Those larger comparisons include backend optimization gains; the shared-backend ratios in Table~\ref{tab:additional_scale_prefill} isolate the additional benefit of routing reduction.

\clearpage
\section{Comparison with Visual-Token Reduction}
\label{app:additional_token_reduction}

Expert reduction and visual-token reduction affect different computation. A token with no routed experts remains available to attention and subsequent layers, with shared-expert computation retained when present. Pruning or compressing visual tokens also changes sequence computation and attention/KV-cache costs. We compare M$^3$MoE with FastV~\citep{fastv} and VisionZip~\citep{visionzip} on seven Kimi-VL benchmarks in Table~\ref{tab:additional_token_reduction}.

\begin{table}[!htbp]
\centering
\caption{Kimi-VL comparison with FastV and VisionZip. Avg.(\%) is the mean of seven task scores normalized by the corresponding full Top-6 score. MMBench is EN Dev and DocVQA is Val Lite. The methods affect different computation components; expert capacity labels do not themselves equate attention or KV-cache costs.}
\label{tab:additional_token_reduction}
\small
\setlength{\tabcolsep}{4pt}
\begin{tabular}{lrrrrrrrr}
\toprule
Method & \makecell{Text\\VQA} & ChartQA & MMStar & MMBench & MME & AI2D & DocVQA & Avg.(\%) \\
\midrule
Full Top-6 & 88.70 & 89.44 & 49.55 & 83.33 & 2201 & 83.61 & 97.78 & 100 \\
\midrule
\multicolumn{9}{c}{$\bar K_v=2$} \\
\midrule
FastV & 88.28 & 85.60 & 47.31 & 81.96 & 2164 & 81.87 & 94.27 & 97.39 \\
VisionZip & 86.10 & 85.60 & 47.09 & 80.67 & 2120 & 80.25 & 91.69 & 95.81 \\
M$^3$MoE & 88.18 & 89.40 & 49.15 & 82.90 & 2195 & 83.26 & 97.32 & \textbf{99.55} \\
\midrule
\multicolumn{9}{c}{$\bar K_v=1$} \\
\midrule
FastV & 87.51 & 81.48 & 44.02 & 79.98 & 2067 & 79.66 & 89.02 & 93.54 \\
VisionZip & 81.81 & 79.96 & 44.65 & 79.55 & 2032 & 76.07 & 78.20 & 90.07 \\
M$^3$MoE & 86.94 & 88.40 & 48.67 & 82.22 & 2163 & 82.45 & 97.26 & \textbf{98.59} \\
\midrule
\multicolumn{9}{c}{$\bar K_v=0.5$} \\
\midrule
FastV & 86.63 & 76.88 & 43.05 & 79.21 & 2032 & 77.43 & 82.02 & 90.62 \\
VisionZip & 77.49 & 73.24 & 43.18 & 78.61 & 1968 & 73.74 & 70.41 & 85.76 \\
M$^3$MoE & 84.23 & 86.65 & 47.95 & 82.39 & 2156 & 82.80 & 97.06 & \textbf{97.68} \\
\bottomrule
\end{tabular}
\end{table}

M$^3$MoE's normalized averages are 99.55\%, 98.59\%, and 97.68\%, exceeding FastV by 2.16, 5.05, and 7.06 percentage points and VisionZip by 3.74, 8.52, and 11.92 points. These results concern the evaluated settings and do not imply that expert reduction universally replaces token reduction. The approaches retain different sequence computation and can be complementary.

\end{document}